\documentclass[letterpaper]{article} %
\usepackage[preprint]{aaai2027}  %
\usepackage[hyphens]{url}  %
\usepackage{graphicx} %
\usepackage{natbib}  %
\usepackage{caption} %
\usepackage{algorithm}
\usepackage{algorithmic}

\usepackage{newfloat}
\usepackage{listings}
\DeclareCaptionStyle{ruled}{labelfont=normalfont,labelsep=colon,strut=off} %
\floatstyle{ruled}
\newfloat{listing}{tb}{lst}{}
\floatname{listing}{Listing}

\usepackage{booktabs}
\usepackage{amsmath}
\usepackage{amssymb}
\usepackage{xcolor}
\usepackage{colortbl}
\usepackage{multirow}
\newcommand{\vicod}{VICOD}

\definecolor{deltared}{RGB}{205,45,35}
\definecolor{deltablue}{RGB}{0,96,180}
\definecolor{baselinegray}{gray}{0.92}
\definecolor{bestred}{RGB}{255,239,230}

\newcommand{\inc}[1]{\textcolor{deltared}{\textit{+#1}}}
\newcommand{\dec}[1]{\textcolor{deltablue}{\textit{-#1}}}
\newcommand{\zerodelta}{\textit{0.00}}

\title{Visual In-Context Learning for Ophthalmic Diagnosis}
\author{
    Jiaxing Shi\textsuperscript{\rm 1}\equalcontrib,
    Jianan Wei\textsuperscript{\rm 2}\equalcontrib,
    Xinrong Zeng\textsuperscript{\rm 2},
    Xiaoge Cao\textsuperscript{\rm 1},
    Xin Zheng\textsuperscript{\rm 1},\\
    Xiaohui Song\textsuperscript{\rm 2},
    Yujia Wang\textsuperscript{\rm 1}\corresponding,
    Jungong Han\textsuperscript{\rm 3},
    Wenguan Wang\textsuperscript{\rm 2}
}
\affiliations{
    \textsuperscript{\rm 1}Zhejiang Sci-Tech University, \textsuperscript{\rm 2}Zhejiang University, \textsuperscript{\rm 3}Tsinghua University\\
    \{shijiaxing017, weijianan.gm, zengxinrong.gm, c17843992017, zhengxin1039\}@gmail.com\\
    \{songxiaohui1991, yujia1673\}@gmail.com, jghan@tsinghua.edu.cn, wenguanwang.ai@gmail.com
}

\usepackage{placeins}
\usepackage{float}

\begin{document}

\maketitle
\begin{abstract}
Medical image diagnosis typically relies on pre-annotated, task-specific datasets to train or fine-tune models for different clinical needs. This paradigm is cumbersome and technically demanding, particularly in highly heterogeneous medical domains with pronounced long-tailed distributions, such as ophthalmology. Large language models can leverage in-context learning to acquire new concepts from more demonstrative examples without fine-tuning. This motivates us to propose \vicod{}, a \underline{V}isual
\underline{I}n-\underline{C}ontext learning framework for
\underline{O}phthalmic \underline{D}iagnosis. \vicod{} formulates visual in-context learning as sequence modeling over a target sample and support images sampled from a dynamic external cohort, enabling adaptive diagnostic support without parameter updates. By expanding the external cohort, \vicod{} can flexibly accommodate long-tailed disease categories and previously unseen diseases. Extensive experiments across multiple ophthalmic diagnostic tasks show that \vicod{} delivers strong performance and improves generalization to long-tailed disease patterns and unseen diseases.
\end{abstract}

\begin{links}
    \link{Code}{https://github.com/sjx-17/VICOD}
\end{links}

\section{Introduction}
\label{sec:introduction}
Deep learning has led to significant strides in the classification, screening, and segmentation of common retinal diseases \citep{gulshan2016development,ting2017development,qiu2024visionfm}.
However, performance on curated datasets does not consistently translate to reliable outcomes in clinical practice, as training and deployment distributions often differ \citep{li2023clinical}.
Recent efforts focus on training medical foundation models on large-scale, multi-source datasets, aiming to enhance transferability and generalization through increased data scale and diversity \citep{zhou2023retfound,qiu2024visionfm}.
Nonetheless, a finite training set is unlikely to encapsulate the full variability of open-world medical data. This limitation is pronounced in ophthalmology for two reasons.
\textbf{First}, ophthalmic data typically follow a long-tailed distribution: common diseases possess abundant labeled samples, whereas rare diseases, fine-grained subtypes, and atypical presentations are sparsely represented \citep{shi2025eyeclip}.
\textbf{Second}, ophthalmic data are highly fragmented across institutions and information systems. Discrepancies in patient populations, imaging devices, acquisition protocols, and clinical workflows limit effective data aggregation and reuse across domains \citep{li2023clinical}.
A straightforward solution is to collect task-specific data for fine-tuning, but its labor and technical demands hinder practical deployment \cite{ding2024clusteringmedical}.

\begin{figure}[t]
    \centering
    \includegraphics[width=\columnwidth]{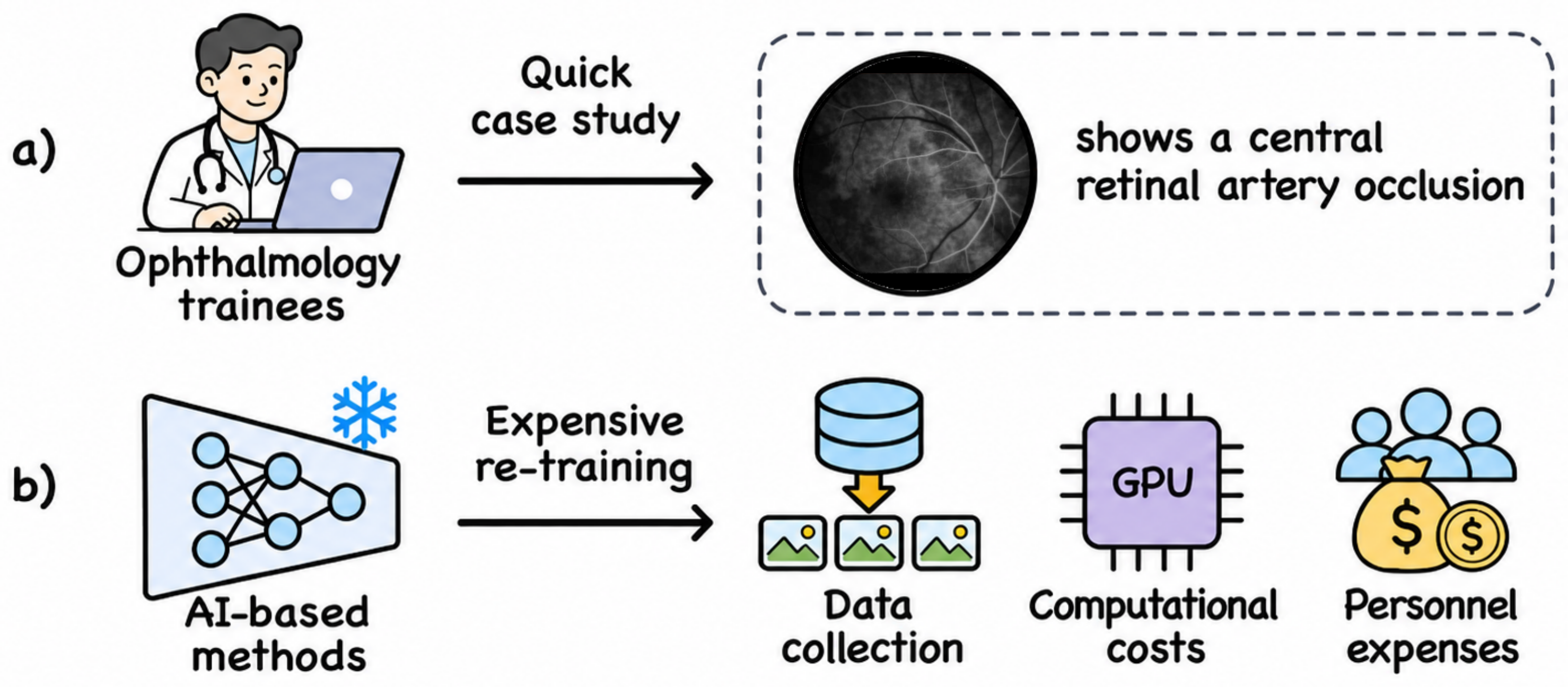}
    \caption{
    \textbf{Motivation.} Ophthalmology trainees can learn new diagnostic concepts from a few annotated cases (a), whereas conventional AI systems require expensive re-training (b).
    }
    \label{fig:motivation}
\end{figure}
In contrast, ophthalmology trainees can often adapt their diagnostic reasoning based on a small number of representative cases.
Consequently, a compelling approach is to enable models to "learn to learn", allowing them to diagnose ophthalmic diseases from provided examples in a manner akin to human learners.
This problem is commonly formalized as meta-learning \cite{qu2026dist}.
In natural language processing, large language models have demonstrated a
closely related capability through in-context learning (ICL): their performance can be substantially improved
by providing a small number of demonstrations within the input context
\citep{brown2020language}.
However, enabling models to acquire ophthalmic diagnostic capabilities directly from visual demonstrations remains largely unexplored.
Motivated by these considerations, we propose \vicod{}, a visual in-context learning framework for ophthalmic diagnosis. \vicod{} adopts episodic meta-training to learn a support-conditioned predictor; at inference time, adaptation is performed through visual context without gradient updates.
The framework comprises three key designs.
\textbf{First}, \vicod{} formulates ophthalmic diagnosis as an episodic $N$-way $K$-shot prediction task, in which each task is specified by a query image and a set of labeled support cases rather than a fixed mapping between images and predefined disease categories.
\textbf{Second}, \vicod{} jointly encodes the query and support image--label pairs as a unified context. Through contextual attention, the query representation aggregates diagnostic evidence from the support images and their episode-local label information to produce a context-conditioned prediction.
\textbf{Third}, an external support memory provides relevant support cases at inference time and can be updated as new labeled cases become available.
Ultimately, these designs make \vicod{} a scalable and adaptable framework that seamlessly bridges the gap between static model predictions and dynamic clinical environments.

\vicod{} is evaluated on a dedicated fundus fluorescein angiography (FFA) cohort assembled specifically for this study from routine clinical records, comprising 49,032 images from 4,982 patients.
Within this cohort, we investigate two uses of external support data, distinguished by whether their disease
categories are represented during training.
For long-tailed recognition, the external cohort provides support cases from seen categories; for  few-shot diagnosis, it provides support cases from categories held out during training.
The former investigates whether \vicod{} can enhance diagnostic performance by leveraging additional samples as context, particularly for rare conditions.
In this setting, \vicod{} achieves a patient-level Macro-F1 of 72.50\% and a tail-class F1 of 50.00\%, outperforming all compared parametric baselines.
The latter evaluates its ability to incorporate samples from previously unseen disease categories to improve the model's generalization capabilities.
\vicod{} achieves a patient-level Macro-F1 of 85.73\% in this setting, outperforming Meta-Baseline \citep{chen2021metabaseline} and FEAT \citep{ye2020feat} by 7.17\% and 13.35\%, respectively.

\section{Related Work}
\label{sec:related}
\paragraph{Retinal Disease Diagnosis.}
Deep learning has advanced medical image segmentation \cite{10385698}, MRI synthesis \cite{zhao2025mtms}, and cardiac function assessment \cite{xu2025echogpt}. Advancements in ophthalmic foundation models, such as RETFound \cite{zhou2023retfound} and natural-to-medical domain adaptation methods like MedMAE \cite{chen2023medmae}, have established strong baselines on standard closed-set benchmarks. However, there is a significant discrepancy between these controlled closed-set evaluations and real-world clinical environments. Clinical data inherently exhibit a long-tailed distribution dominated by common diseases, alongside the continuous emergence of unseen pathologies \cite{ghassemi2021false, kelly2022challenges}. This open-world nature poses a severe generalization bottleneck for existing diagnostic architectures \cite{shi2021unseen}. Related visual research explores clustering-based representations \cite{chen2024neuralclustering} and compositional zero-shot recognition \cite{qu2025cluspro,wu2025logiczsl}.
Existing solutions to long-tailed recognition and task adaptation generally rely on optimization-based interventions. For long-tailed recognition, methods often employ re-weighting objectives \cite{lin2017focal, cao2019learning} or complex re-sampling strategies \cite{buda2018systematic,cai2026beyondfrequency} to coerce the model into fitting rare samples. When adapting to novel diseases, the conventional paradigm involves global fine-tuning on target-domain data \cite{tajbakhsh2016convolutional}. More recently, Parameter-Efficient Fine-Tuning (PEFT) methods \cite{hu2024iclsam,jia2022vpt,han2023e2vpt,han2024facing,fan2025mapinstructor} reduce the computational cost of full fine-tuning. Despite these efforts, implicitly compressing disease features into static model weights suffers from inherent limitations \cite{long2022retrieval,wang2023dnc,zhou2022prototype,liang2022gmmseg}. Long-tailed optimization techniques often compromise the representation capacity for common majority classes \cite{kang2020decoupling}.
Both full fine-tuning and PEFT also require task-specific gradient-based optimization to incorporate newly available labeled clinical cases into the model \cite{kirkpatrick2017overcoming}.

External memory has been explored for case-specific adaptation in video object segmentation \cite{lu2020episodic}. In contrast to task-specific parameter updates, \vicod{} uses an updatable external memory of labeled cases as visual support context, enabling newly available diagnostic evidence to inform predictions for rare or previously unseen diseases without updating model parameters.

\paragraph{Visual In-Context Learning (ICL).}
ICL was initially studied in Natural Language Processing, where large models can infer task requirements from a small number of demonstrations without updating their parameters \cite{brown2020language}. Training-free context anchoring has also been explored in language models \cite{liu2026sinktrack}. ICL has been extended to computer vision as visual ICL \cite{bar2022visual}. Conventional adaptation methods require task-specific optimization on labeled data \cite{tajbakhsh2016convolutional}. In contrast, visual ICL conditions query prediction on a few paired visual input--output demonstrations at inference time, defining the task and enabling adaptation without additional gradient updates.
Representative methods such as Painter \cite{wang2023painter} and SegGPT \cite{wang2023seggpt} formulate different visual tasks through image concatenation, grid organization, or masked image prediction. These studies demonstrate the potential of example-conditioned reasoning in few-shot settings \cite{lu2022relational}. However, their performance is sensitive to demonstration selection and organization \cite{zhang2024instruct}, while existing context construction strategies \cite{bar2022visual,zhang2024instruct} mainly target natural-image benchmarks and emphasize similarity in global semantic content or spatial structure.

Visual ICL has also been explored in medical imaging, particularly for reference-conditioned segmentation \cite{butoi2023universeg,hu2024iclsam}. Nevertheless, its application to fine-grained disease classification remains less studied. Directly transferring natural-image frameworks to retinal images is challenging because retinal diseases are often characterized by small, localized lesions, high inter-class similarity, and overlapping pathological patterns. Simple spatial concatenation may weaken subtle diagnostic evidence, while randomly selected demonstrations may provide insufficient information for rare or previously unseen diseases.
Support-conditioned visual ICL for long-tailed and novel retinal disease classification therefore remains insufficiently investigated. \vicod{} combines explicit exemplar selection with feature-level visual conditioning, allowing relevant cases from an external memory to support inference-time classification without task-specific parameter updates.

\begin{figure*}[t]
    \centering
    \includegraphics[width=\textwidth,page=1]{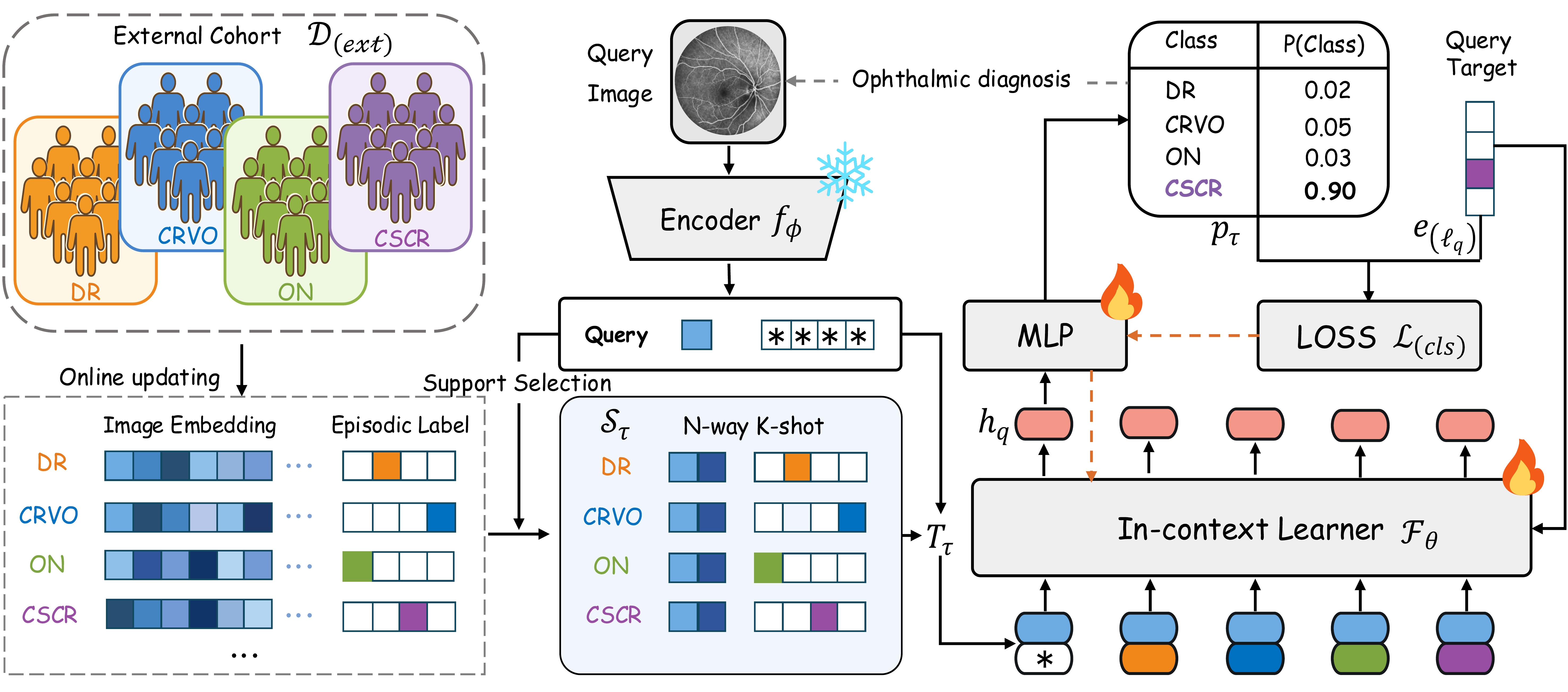}
    \caption{\textbf{Overview of \vicod{}.} A frozen encoder embeds FFA images. For each
query, \vicod{} constructs an $N$-way $K$-shot support context from the external cohort, forms an episodic sequence, and predicts the diagnosis with an in-context learner.}
    \label{fig:method}
\end{figure*}
\section{Method}
\label{sec:method}

\subsection{Framework Overview}
\label{sec:overview}

Figure~\ref{fig:method} provides an overview of \vicod{}.
Given a query FFA image and a set of labeled support images, a frozen ophthalmic image encoder first extracts their visual representations.
The support representations are combined with their episode-local labels to form a labeled context, while a constant placeholder is provided as the query's label input before label projection.
A visual in-context learner then relates the query representation to the labeled support context and predicts its label within the current episodic label space.
By conditioning predictions on support image--label pairs rather than a fixed disease-specific classifier, \vicod{} can use external reference cases to address long-tailed diseases and can recognize novel diseases from a small number of labeled examples without parameter updates.
Notably, the external cohort can be flexibly assembled from training cases, newly acquired clinical data, or targeted collections of rare diseases.

\subsection{Ophthalmic Visual In-Context Learning}
\label{sec:formulation}
\vicod{} aims to acquire the capability to learn classification criteria directly from the visual context, akin to learning-to-learn or meta-learning methods \cite{finn2017maml,snell2017prototypical,mishra2018snail}.
Accordingly, we formulate ophthalmic diagnosis using an episodic training strategy as an $N$-way $K$-shot prediction task.
Let \(\mathcal{X}\) and \(\mathcal{Y}\) denote the image and label spaces, respectively.
The primary and external cohorts are defined as
\begin{equation}
\mathcal{D}_{\mathrm{pri}}
=\{(x_l^{p},y_l^{p})\}_{l=1}^{L_{p}},
\qquad
\mathcal{D}_{\mathrm{ext}}
=\{(x_l^{\mathrm{e}},y_l^{\mathrm{e}})\}_{l=1}^{L_{e}},
\end{equation}
where both datasets are subsets of $\mathcal{X}\times\mathcal{Y}$.
During episodic training, the label set $\mathcal{C}_{\tau}$ is constructed via episodic class sampling, with both query and support cases sampled without overlap from $\mathcal{D}_{\mathrm{pri}}$.
Conversely, at validation and inference, $\mathcal{C}_{\tau}$ is fixed to the complete label space of the corresponding split (thus independent of the query label), while query cases are drawn from the evaluation cohort and support cases from a patient-disjoint labeled support cohort.
This support cohort is instantiated as $\mathcal{D}_{\mathrm{ext}}$ in the long-tailed setting and as the novel-class support split in the few-shot setting.
For the episode-local label space, we sample a random bijection
\begin{equation}
    \pi_{\tau}:\mathcal{C}_{\tau}\rightarrow\{1,\ldots,N\},
    \qquad
    \ell_c=\pi_{\tau}(c),
    \label{eq:local_label_mapping}
\end{equation}
which maps each global disease label $c$ to an episode-local label $\ell_c$.
For each class $c\in\mathcal{C}_{\tau}$, $K$ labeled cases are selected from the support pool of the corresponding training or inference stage to form the support set:
\begin{equation}
\mathcal{S}_{\tau}
 =\{(x_{c,k}^{e},\pi_{\tau}(c)):c\in\mathcal{C}_{\tau},\
 k=1,\ldots,K\}.
\end{equation}
Given a query case $(x_q,y_q)\in\mathcal{D}_{\mathrm{pri}}$ with
$y_q\in\mathcal{C}_{\tau}$, its episode-local target is $\ell_q=\pi_{\tau}(y_q)$. Conditioned on the query image and support set, \vicod{} models the conditional probability of its episode-local label as $p_{\theta}(\ell_q\mid x_q,\mathcal{S}_{\tau})$.
We minimize the expected query classification loss over episodes:
\begin{equation}
\label{eq:diagnosis}
\mathcal{L}(\theta)
=
\mathbb{E}_{\tau}
\left[
\mathcal{L}_{\mathrm{cls}}
\left(
p_{\theta}(\cdot\mid x_q,\mathcal{S}_{\tau}),
\ell_q
\right)
\right].
\end{equation}

At inference, we consider two diagnostic settings.
For \textit{long-tailed} diagnosis, the query cohort and external support cohort share the same disease label space, and the latter provides additional reference cases for support-conditioned prediction.
For \textit{few-shot} diagnosis, the model is trained on a base-class label space $\mathcal{Y}_{\mathrm{base}}$ and evaluated on episodes constructed from a disjoint novel-class label space $\mathcal{Y}_{\mathrm{novel}}$, where $\mathcal{Y}_{\mathrm{base}}\cap\mathcal{Y}_{\mathrm{novel}}=\varnothing$.
Each novel-class episode contains labeled support cases and an unlabeled query case from $\mathcal{Y}_{\mathrm{novel}}$.
In both settings, the episode-specific mapping $\pi_{\tau}$ is constructed from the global disease labels of the support cases and is therefore known at inference time.
Given a query image $x_q$ and its support context $\mathcal{S}_{\tau}$, \vicod{} first predicts an episode-local label and then maps it back to the corresponding label in the global disease label space:
\begin{equation}
\hat{\ell}_{\tau}
=\arg\max_{\ell\in\{1,\ldots,N\}}
p_{\theta}(\ell\mid x_q,\mathcal{S}_{\tau}),
~~~~
\hat{y}_{\tau}=\pi_{\tau}^{-1}(\hat{\ell}_{\tau}).
\label{eq:global_prediction}
\end{equation}
This unified inference procedure enables \vicod{} to improve diagnostic performance through external support augmentation in the \textit{long-tailed} setting and to recognize novel classes from labeled support examples in the \textit{few-shot} setting.

\subsection{Ophthalmic Context Tokenization}
Given an episode $\tau$, we encode the query image and its associated support cases into a unified sequence of visual--label tokens.
Specifically, an ophthalmic image encoder $f_{\phi}$ first maps each image to a $d_v$-dimensional representation:
\begin{equation}
    z_{c,k}=f_{\phi}(x_{c,k}^{e}),
    \qquad
    z_q=f_{\phi}(x_q),
\end{equation}
where $z_{c,k}$ denotes the representation of the $k$-th support image from class $c$, and $z_q$ denotes the query representation.
The encoder remains frozen during training, allowing the in-context learner to operate on stable visual representations.

To expose the diagnostic meaning of each support case, we associate its visual representation with its episode-local label $\ell_c\!=\!\pi_{\tau}(c)$.
Let $e_{\ell_c}\!=\!\operatorname{onehot}(\ell_c)\!\in\!\{0,1\}^{N}$ denote the corresponding one-hot encoding within the current $N$-way episode.
The visual representation and label are independently mapped into a shared embedding dimension and concatenated to form a support token:
\begin{equation}
    t_{c,k}
    =
    [
        g_{\theta_v}(z_{c,k});
        g_{\theta_y}(e_{\ell_c})
    ],
\end{equation}
where $g_{\theta_v}$ and $g_{\theta_y}$ are learnable visual and label projection functions, respectively.
Both projections produce 512-dimensional embeddings, resulting in a 1024-dimensional token.
For the query image, we use a constant placeholder $e_q$ filled with $-1$, matching the support-label dimension:
\begin{equation}
    t_q = [ g_{\theta_v}(z_q); g_{\theta_y}(e_q) ].
\end{equation}
The resulting ophthalmic context is organized as
\begin{equation}
    \mathbf{T}_{\tau}
    =
    [t_{c_1,1},\ldots,t_{c_1,K},
     \ldots,
     t_{c_N,1},\ldots,t_{c_N,K},t_q],
\end{equation}
where $(c_1,\ldots,c_N)$ is an ordering of the classes in $\mathcal{C}_{\tau}$.
Importantly, the episode-local labels do not encode fixed disease semantics.
Instead, each label serves as a relative class identifier whose diagnostic meaning is grounded in the associated support images within the current episode.

\subsection{Ophthalmic Contextual Reasoning}
\label{sec:visual_icl_reasoning}
Based on the constructed ophthalmic context sequence $\mathbf{T}_{\tau}$,
we employ an in-context learner $\mathcal{F}_{\theta_f}$ to model the relationships
between the query and the labeled support cases:
\begin{equation}
    \mathbf{H}_{\tau}
    =
    [h_{c_1,1},\ldots,h_{c_N,K},h_q]
    =
    \mathcal{F}_{\theta_f}(\mathbf{T}_{\tau}),
\end{equation}
where $\mathbf{H}_{\tau}$ contains the contextualized token representations and $h_q$ corresponds to the query token.
The in-context learner employs non-causal bidirectional self-attention, allowing the query representation $h_q$ to aggregate diagnostically relevant evidence from all labeled support cases.
The resulting representation therefore characterizes the query relative to the disease patterns demonstrated in the current context and is used for episode-local classification.

The context-aware query representation is passed to a learnable prediction head $g_{\theta_o}$, which produces diagnostic logits over the $N$ episode-local classes:
\begin{equation}
    s_{\tau}=g_{\theta_o}(h_q),
\end{equation}
where $s_{\tau}\in\mathbb{R}^{N}$.
Applying softmax normalization to these logits yields the conditional probability distribution used by the episodic classification objective in Eq.~\eqref{eq:diagnosis}.

\subsection{Episodic Training}
\label{sec:episodic_learning}
During training, each episode is centered on a query case whose disease is included in the episode class set, while the remaining classes are sampled from the training label space.
The bijection $\pi_{\tau}$ in Eq.~\eqref{eq:local_label_mapping} is resampled independently for every episode, such that the same disease may be associated with different local class indices across episodes.
For each selected disease, $K$ support cases are sampled to construct the visual context.
The query patient is excluded from the support pool to prevent information leakage, and support cases are drawn from distinct patients whenever sufficient eligible cases are available.
Both the class composition and support cases are resampled across epochs, exposing each query to diverse diagnostic contexts.
These variations encourage \vicod{} to infer visual--label correspondences from the current context instead of associating individual output positions with fixed disease identities.

Only the query prediction contributes to the training objective.
For a query with global disease label $y_q$, let $\ell_q=\pi_{\tau}(y_q)$ and $p_{q,\ell_q}=p_{\theta}(\ell_q\mid x_q,\mathcal{S}_{\tau})$.
In our implementation, we instantiate the classification objective in Eq.~\eqref{eq:diagnosis} as a class-weighted focal loss:
\begin{equation}
    \mathcal{L}_{\mathrm{cls}}
    =
    -\alpha_{y_q}
    \left(1-p_{q,\ell_q}\right)^{\gamma}
    \log p_{q,\ell_q},
    \qquad \gamma=2,
    \label{eq:episodic_focal_loss}
\end{equation}
where $\alpha_{y_q}$ denotes the class weight associated with the global disease label $y_q$, and $\gamma$ is the focusing parameter, which is set to $2$ in all experiments.
Specifically, for a class $c$ containing $n_c$ training samples, we define the weight as $\alpha_c\!\propto\!\sqrt{n_{\max}/n_c}$, where $n_{\max}\!=\!\max_c n_c$. These weights are subsequently normalized to maintain a unit mean across all training classes. Finally, this loss function is used to jointly optimize $g_{\theta_v}$, $g_{\theta_y}$, $\mathcal{F}_{\theta_f}$, and $g_{\theta_o}$ in an end-to-end manner.

\subsection{Implementation Details}
\vicod{} utilizes the frozen visual encoder of VisionFM~\citep{qiu2024visionfm} to extract 768-dimensional image representations.
The image representations and their corresponding one-hot-encoded support labels are independently projected into 512-dimensional embedding spaces and then concatenated to form a 1024-dimensional token for each support example.
The in-context learner $\mathcal{F}_{\theta_f}$ is implemented as a standard four-layer Transformer encoder, with each layer comprising four attention heads, a 2048-dimensional feed-forward network, and a dropout rate of 0.2.
We train \vicod{} for 200 epochs using AdamW with a batch size of 512, a weight decay of $10^{-5}$ and gradient clipping at 0.5.
The learning rate is linearly warmed up to $2 \times 10^{-4}$ over the first 10 epochs, held constant for 5 epochs, and then logarithmically decayed to $10^{-5}$.
All reported results are averaged over five random seeds, with each independent run executed on a single GeForce RTX 4090 GPU.

\section{Experiments}
\label{sec:experiments}

\subsection{Datasets}
\label{sec:datasets}

\paragraph{Dataset Acquisition.}
We construct a fundus fluorescein angiography (FFA) dataset comprising 49,032 images from 4,982 patients.
Images are acquired using an ophthalmic imaging system manufactured by Heidelberg Engineering (Heidelberg, Germany).
The dataset includes images from both eyes and multiple frames spanning different angiographic phases and retinal fields. Therefore, each patient may contribute multiple correlated images.

\paragraph{Dataset Annotation.}
We use disease diagnoses associated with FFA examinations in the hospital clinical records as the reference standard.
All labels are independently reviewed and cross-validated by three senior clinicians to ensure annotation accuracy.
The original diagnostic terms are standardized and mapped to a predefined set of disease categories.
Each patient is assigned one primary disease label according to the corresponding clinical diagnosis, and all FFA images from the same patient inherit this primary disease label.

\paragraph{Dataset Splits.}
All experiments employ patient-level data splitting to prevent information leakage.
Images from the same patient, regardless of the eye or angiographic phase, are strictly kept in the same subset.
For long-tailed diagnosis, the training, validation, and test sets
share four disease categories: diabetic retinopathy (DR), central
retinal vein occlusion (CRVO), optic neuropathy (ON), and central
serous chorioretinopathy (CSCR), with the first three serving as head
categories and CSCR as the tail category. A separate patient-disjoint
external memory contains additional labeled cases that are excluded
from parameter optimization and used only as support context during
inference.
For few-shot diagnosis, the disease categories are partitioned into three disjoint sets: base classes for training (diabetic retinopathy [DR], maculopathy [Mac], central serous chorioretinopathy [CSCR], optic neuropathy [ON]), validation classes for tuning (central retinal artery occlusion [CRAO], retinitis pigmentosa [RP]), and unseen classes for final evaluation (tumor, buried optic disc drusen [BODD]). Detailed per-class patient and image counts are provided
in the appendix.

\subsection{Experimental Setup}
\label{sec:setup}

\paragraph{Episodic Protocols.}
Each episode contains a labeled support set and one query image.
During training, the episode class set is constructed through episodic sampling.
During validation and testing, the class set is fixed to the complete candidate label space of the corresponding split and is therefore constructed independently of the query label.
An $N$-way $K$-shot support set contains $K$ labeled examples from each candidate class.
To prevent patient-level information leakage, support and query images within each episode are required to originate from different patients.
For long-tailed diagnosis, 4-way 5-shot episodes are used throughout training, validation, and testing.
For few-shot diagnosis, the model is meta-trained on the four base classes using 4-way 5-shot episodes, whereas validation and testing are conducted on novel classes using 2-way 2-shot episodes.

\paragraph{Metrics.}
We evaluate model performance at both the image and patient levels.
For \textit{image-level evaluation}, we treat each FFA image as an independent query and compute the metrics from its predicted class.
For \textit{patient-level evaluation}, we aggregate the outputs of all FFA images belonging to the same patient by averaging their class logits and assign the class with the highest mean logit as the final patient-level prediction.
At both levels, we report accuracy, which measures the overall proportion of correct predictions but is susceptible to class imbalance, alongside Macro-F1, which assigns equal importance to each disease category by averaging class-wise F1 scores, and the area under the receiver operating characteristic curve (AUROC), which evaluates the threshold-independent discriminative ability of the model based on its prediction scores. For long-tailed diagnosis, considering the long-tailed class distribution, we replace standard accuracy with balanced accuracy (BAcc.) and compute macro-averaged AUROC so that each disease category contributes equally to the overall evaluation. We additionally report Recall and F1 for the tail class to assess the model's sensitivity to rare cases and its balance between precision and recall.

\paragraph{Baselines.}
For long-tailed diagnosis, we train MLP classification heads on frozen representations extracted by VisionFM~\citep{qiu2024visionfm} using four alternative objectives: standard cross-entropy and three specialized losses designed to address class imbalance, including class-weighted focal loss \citep{lin2017focal}, LDAM with deferred re-weighting (LDAM-DRW) \citep{cao2019learning}.
For few-shot diagnosis, we compare several established baselines: \mbox{$K$-nearest neighbors} (KNN, $K=1$) \citep{cover1967nearest}, Prototype \citep{snell2017prototypical}, Support Logistic Regression \citep{tian2020rethinking}, Meta-Baseline \citep{chen2021metabaseline}, and FEAT \citep{ye2020feat}.
Specifically, KNN classifies each query based on its cosine similarity to the support embeddings.
Prototype represents each class using the mean of its support embeddings, whereas Support Logistic Regression fits a linear classifier on the support set of the current episode.
Meta-Baseline performs classification using cosine similarities to these class prototypes, while FEAT dynamically adapts episode-specific prototypes via an attention-based set-to-set transformation.
For fairness, all methods are evaluated using the identical support and query episodes.

\subsection{Main Results}
\label{sec:main_results}
\begin{table*}[t]
\centering
{\small
\setlength{\tabcolsep}{0.45mm}
\begin{tabular*}{\textwidth}{
@{\extracolsep{\fill}}
l|rr|rr||rr|rr|rr||rr|rr|rr@{}
}
\toprule

\multirow{2}{*}{\textbf{Method}} &
\multicolumn{4}{c||}{\textbf{Tail-class Recognition}} &
\multicolumn{6}{c||}{\textbf{Patient-level Overall}} &
\multicolumn{6}{c}{\textbf{Image-level Overall}} \\

\cmidrule(lr){2-5}
\cmidrule(lr){6-11}
\cmidrule(lr){12-17}

& \multicolumn{1}{c}{Recall}
& \multicolumn{1}{c|}{$\triangle$}
& \multicolumn{1}{c}{F1}
& \multicolumn{1}{c|}{$\triangle$}

& \multicolumn{1}{c}{Macro-F1}
& \multicolumn{1}{c|}{$\triangle$}
& \multicolumn{1}{c}{BAcc.}
& \multicolumn{1}{c|}{$\triangle$}
& \multicolumn{1}{c}{AUROC}
& \multicolumn{1}{c||}{$\triangle$}

& \multicolumn{1}{c}{Macro-F1}
& \multicolumn{1}{c|}{$\triangle$}
& \multicolumn{1}{c}{BAcc.}
& \multicolumn{1}{c|}{$\triangle$}
& \multicolumn{1}{c}{AUROC}
& \multicolumn{1}{c}{$\triangle$} \\

\midrule

Linear
& 0.00  & \dec{19.23}
& 0.00  & \dec{31.25}
& 61.39 & \dec{5.98}
& 60.21 & \dec{5.61}
& \textbf{96.49} & \inc{1.01}
& 56.14 & \dec{3.78}
& 54.61 & \dec{4.97}
& 87.04 & \dec{1.90} \\

CE
& 3.85  & \dec{15.38}
& 7.41  & \dec{23.84}
& 62.52 & \dec{4.85}
& 61.28 & \dec{4.54}
& 96.35 & \inc{0.87}
& 56.77 & \dec{3.15}
& 55.55 & \dec{4.03}
& \textbf{89.86} & \inc{0.92} \\

Focal
& 15.38 & \dec{3.85}
& 25.81 & \dec{5.44}
& 65.94 & \dec{1.43}
& 65.47 & \dec{0.35}
& 96.00 & \inc{0.52}
& 60.09 & \inc{0.17}
& 60.58 & \inc{1.00}
& 89.01 & \inc{0.07} \\

\rowcolor{baselinegray}
LDAM-DRW
& 19.23 & \zerodelta
& 31.25 & \zerodelta
& 67.37 & \zerodelta
& 65.82 & \zerodelta
& 95.48 & \zerodelta
& 59.92 & \zerodelta
& 59.58 & \zerodelta
& 88.94 & \zerodelta \\

\midrule

\rowcolor{bestred}
\textbf{\vicod{}}
& \textbf{38.46} & \inc{19.23}
& \textbf{50.00} & \inc{18.75}
& \textbf{72.50} & \inc{5.13}
& \textbf{72.52} & \inc{6.70}
& 95.77 & \inc{0.29}
& \textbf{60.89} & \inc{0.97}
& \textbf{61.64} & \inc{2.06}
& 88.98 & \inc{0.04} \\

\bottomrule
\end{tabular*}
}

\caption{
Long-tailed FFA diagnosis on the in-house dataset.
{\textbf{Gray Background}}
indicates the LDAM-DRW, while
{\textbf{Peach Background}}
highlights \vicod{}.
\textbf{Bold} denotes the best results, and
\textcolor{deltared}{\textit{red}}/
\textcolor{deltablue}{\textit{blue}} values indicate
increases/decreases relative to LDAM-DRW. Entries report means over five random seeds; complete per-seed
results are provided in the appendix.
}
\label{tab:memory_main}
\end{table*}
\begin{table*}[t]
\centering

{\small
\setlength{\tabcolsep}{1mm}
\arrayrulecolor{black}
\doublerulesepcolor{white}

\begin{tabular*}{\textwidth}{@{\extracolsep{\fill}}l|rr|rr|rr||rr|rr|rr@{}}
\toprule

\multirow{2}{*}{\textbf{Method}} &
\multicolumn{6}{c||}{\textbf{Image-level}} &
\multicolumn{6}{c}{\textbf{Patient-level}} \\

\cmidrule(lr){2-7}
\cmidrule(lr){8-13}

& \multicolumn{1}{c}{Macro-F1}
& \multicolumn{1}{c|}{$\triangle$}
& \multicolumn{1}{c}{Accuracy}
& \multicolumn{1}{c|}{$\triangle$}
& \multicolumn{1}{c}{AUROC}
& \multicolumn{1}{c||}{$\triangle$}

& \multicolumn{1}{c}{Macro-F1}
& \multicolumn{1}{c|}{$\triangle$}
& \multicolumn{1}{c}{Accuracy}
& \multicolumn{1}{c|}{$\triangle$}
& \multicolumn{1}{c}{AUROC}
& \multicolumn{1}{c}{$\triangle$} \\

\midrule

KNN
& 59.34 & \dec{8.14}
& 59.57 & \dec{8.55}
& 60.10 & \dec{11.94}
& 74.73 & \dec{3.83}
& 75.00 & \dec{3.75}
& 79.84 & \dec{8.73} \\

Prototype
& 62.21 & \dec{5.27}
& 62.90 & \dec{5.22}
& 64.64 & \dec{7.40}
& 74.72 & \dec{3.84}
& 75.00 & \dec{3.75}
& 82.54 & \dec{6.03} \\

Support LR
& 62.10 & \dec{5.38}
& 62.75 & \dec{5.37}
& 64.77 & \dec{7.27}
& 74.72 & \dec{3.84}
& 75.00 & \dec{3.75}
& 81.59 & \dec{6.98} \\

FEAT
& 61.36 & \dec{6.12}
& 63.04 & \dec{5.08}
& 66.04 & \dec{6.00}
& 72.38 & \dec{6.18}
& 75.00 & \dec{3.75}
& 84.76 & \dec{3.81} \\

\doublerulesepcolor{baselinegray}
\rowcolor{baselinegray}
Meta-Baseline
& 67.48 & \zerodelta
& 68.12 & \zerodelta
& 72.04 & \zerodelta
& 78.56 & \zerodelta
& 78.75 & \zerodelta
& 88.57 & \zerodelta \\

\doublerulesepcolor{white}
\midrule

\doublerulesepcolor{bestred}
\rowcolor{bestred}
\textbf{\vicod{}}
& \textbf{70.30} & \inc{2.82}
& \textbf{71.01} & \inc{2.89}
& \textbf{78.10} & \inc{6.06}
& \textbf{85.73} & \inc{7.17}
& \textbf{86.25} & \inc{7.50}
& \textbf{94.29} & \inc{5.72} \\

\doublerulesepcolor{white}
\bottomrule

\end{tabular*}
}

\caption{
Base-to-novel few-shot FFA diagnosis on the in-house dataset.
{\textbf{Gray Background}}
indicates the Meta-Baseline, while
{\textbf{Peach Background}}
highlights \vicod{}.
\textbf{Bold} denotes the best results, and
\textcolor{deltared}{\textit{red}}/
\textcolor{deltablue}{\textit{blue}} values indicate
increases/decreases relative to Meta-Baseline. Entries report means over five random seeds; complete per-seed
results are provided in the appendix.
}
\label{tab:ffa_main}
\end{table*}
\paragraph{Long-tailed Diagnosis.}
Table~\ref{tab:memory_main} presents the results of the long-tailed diagnosis experiment.
At the \textit{patient-level}, \vicod{} achieves the highest Macro-F1 of \textbf{72.50\%} and BAcc. of \textbf{72.52\%}, improving over LDAM-DRW by 5.13\% and 6.70\%.
 \vicod{} significantly improves performance for the tail class compared to LDAM-DRW, with CSCR recall increasing from 19.23\% to \textbf{38.46\%} (a 19.23\% gain) and the F1 score rising from 31.25\% to \textbf{50.00\%} (an 18.75\% gain).
At the \textit{image-level}, \vicod{} improves Macro-F1 and BAcc. over Focal by 0.80\% and 1.06\%, respectively.
Furthermore, it yields a Macro-AUROC score of 88.98\%, surpassing LDAM-DRW (88.94\%) by 0.04\%.
Overall, these results demonstrate that \vicod{} effectively leverages external support context for ophthalmic diagnosis under long-tailed distributions.

\paragraph{Few-shot Diagnosis.}

These results show that \vicod{} can recognize novel diseases from 2-way 2-shot support episodes without updating its parameters.
Table~\ref{tab:ffa_main} details the base-to-novel transfer results for the two unseen disease categories. \vicod{} consistently ranks first across all six metrics. At the \textit{image-level}, it delivers a Macro-F1 of \textbf{70.30\%}, an accuracy of \textbf{71.01\%}, and an AUROC of \textbf{78.10\%}, surpassing the strongest image-level baseline, Meta-Baseline, by margins of 2.82\%, 2.89\%, and 6.06\%, respectively.
This advantage becomes even more pronounced when predictions are aggregated at the \textit{patient-level}.
\vicod{} achieves a Macro-F1 of \textbf{85.73\%}, an accuracy of \textbf{86.25\%}, and an AUROC of \textbf{94.29\%}.
This surpasses Meta-Baseline, the strongest patient-level baseline, by 7.17\%, 7.50\%, and 5.72\%, respectively.
Furthermore, it outperforms FEAT and Support Logistic Regression by substantial Macro-F1 margins of 13.35\% and 11.01\%.
These results demonstrate that \vicod{} can effectively recognize novel diseases from 2-way 2-shot support episodes without requiring parameter updates.

\subsection{Ablation Study}
\paragraph{Context Utilization.}
We evaluate the utilization of support context by systematically removing support tokens, retaining only images or labels, and permuting the image--label correspondences. \begin{table*}[t]
\centering
{\small
\setlength{\tabcolsep}{1mm}
\begin{tabular*}{\textwidth}{@{\extracolsep{\fill}}l|ccc||ccc||cc|ccc@{}}
\toprule
\multirow{2}{*}{\textbf{Context Setting}} &
\multicolumn{3}{c||}{\textbf{Support Context}} &
\multicolumn{3}{c||}{\textbf{Few-shot Diagnosis}} &
\multicolumn{5}{c}{\textbf{Long-tailed Diagnosis}} \\
\cmidrule(lr){2-4}\cmidrule(lr){5-7}\cmidrule(lr){8-12}
& Images & Labels & Pairing
& Macro-F1 & Accuracy & AUROC
& CSCR Recall & CSCR F1 & Macro-F1 & BAcc. & AUROC \\
\midrule
Query Only
& -- & -- & --
& 57.24 & 57.50 & 57.46
& 19.23 & 5.00
& 19.36 & 23.13 & 46.36 \\
Image Only
& \checkmark & -- & --
& 52.07 & 52.50 & 52.38
& 11.54 & 3.23
& 19.87 & 22.74 & 46.65 \\
Label Only
& -- & \checkmark & --
& 45.60 & 46.25 & 46.67
& 15.38 & 4.40
& 19.81 & 22.37 & 50.64 \\
Permuted Labels
& \checkmark & \checkmark & $\times$
& 15.23 & 16.25 & 9.52
& 11.54 & 1.59
& 2.37 & 4.75 & 23.51 \\
\midrule
\textbf{Full Context}
& \checkmark & \checkmark & \checkmark
& \textbf{85.73} & \textbf{86.25} & \textbf{94.29}
& \textbf{38.46} & \textbf{50.00}
& \textbf{72.50} & \textbf{72.52} & \textbf{95.77} \\
\bottomrule
\end{tabular*}
}
\caption{
Ablation study of support-context utilization in \vicod{} for few-shot and
long-tailed diagnosis at the patient level (tail class: CSCR).
$\checkmark$: available component or preserved pairing; --: inapplicable entry; $\times$: permuted image-label pairing.
}
\label{tab:context_ablation}
\end{table*}As shown in Table~\ref{tab:context_ablation}, the Full Context configuration yields the best performance across both settings.
In the few-shot diagnosis scenario, it achieves a patient-level Macro-F1 of \textbf{85.73\%}, compared to 57.24\% for Query Only and a mere 15.23\% for Permuted Labels.
Similarly, in long-tailed diagnosis, Full Context attains a CSCR F1 of \textbf{50.00\%} and a Macro-F1 of \textbf{72.50\%}, whereas the CSCR F1 drops drastically to 5.00\% and 1.59\% under the Query Only and Permuted Labels settings, respectively.
These results confirm that \vicod{} relies heavily on both comprehensive support information and accurate image--label correspondence.

\paragraph{External Memory Scaling.}
We vary the number of patients in the external memory while keeping the model and evaluation protocol fixed.
\begin{table}[t]
\centering
{\small
\setlength{\tabcolsep}{2.75pt}
\renewcommand{\arraystretch}{1.08}
\begin{tabular}{l|cc|ccc}
\toprule
\multirow{2}{*}{\textbf{Memory Setting}} &
\multicolumn{2}{c|}{\textbf{CSCR}} &
\multicolumn{3}{c}{\textbf{Patient-level Overall}} \\
\cmidrule(lr){2-3}\cmidrule(lr){4-6}
& Recall & F1 & Macro-F1 & BAcc. & AUROC \\
\midrule
\textit{w/o} Memory & 23.08 & 35.29 & 68.12 & 69.11 & 94.26 \\
\midrule
10          & 23.08 & 35.29 & 68.34 & 69.12 & 95.15 \\
20          & 26.92 & 40.00 & 69.49 & 69.96 & 95.32 \\
45          & 34.62 & 48.65 & 72.22 & 72.12 & 95.56 \\
All    & \textbf{38.46} & \textbf{50.00} & \textbf{72.50} & \textbf{72.52} & \textbf{95.77} \\
\bottomrule
\end{tabular}
}
\caption{Effect of external memory size on long-tailed diagnosis. All results are reported at the \textit{patient-level}. \textit{w/o Memory} denotes inference without memory, whereas 68 (All) represents the full memory used in our main experiments.}
\label{tab:memory_size}
\end{table}
As shown in Table~\ref{tab:memory_size}, the long-tailed diagnostic performance improves with the addition of all patients to the external memory.
With all patients, CSCR recall and F1 improved from 23.08\% and 35.29\% to 38.46\% and 50.00\%, respectively. Patient-level Macro-F1 and BAcc. also increased, from 68.12\% and 69.11\% to \textbf{72.50\%} and \textbf{72.52\%}.
Ultimately, these performance gains saturate as the memory capacity reaches more patients.

\subsection{Further Analysis}
\label{sec:further_analysis}

\begin{figure*}[t]
    \centering
    \includegraphics[width=0.96\textwidth]
    {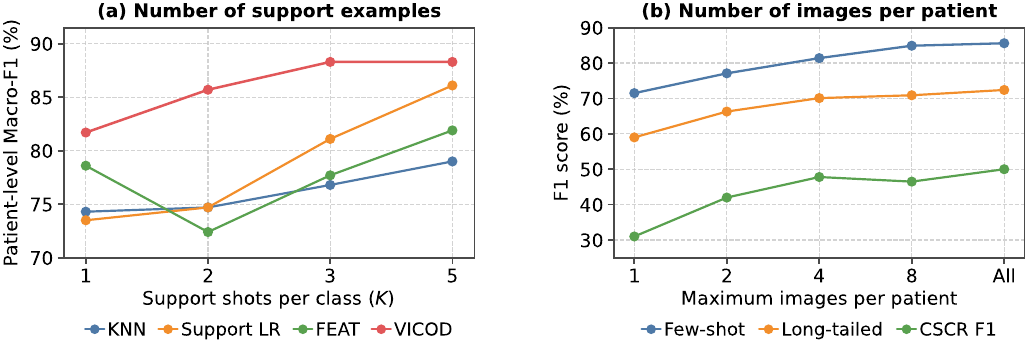}
    \caption{
    Further analysis of the amount of diagnostic evidence available
    to \vicod{}. (a) Patient-level Macro-F1 under different numbers
    of support examples per class in few-shot diagnosis.
    (b) Patient-level performance under different maximum numbers of images per patient, reported as Few-shot Macro-F1, Long-tailed Macro-F1, and CSCR F1.
    }
    \label{fig:further_analysis}
\end{figure*}

\paragraph{Number of Shots.}
We evaluate the sensitivity to the number of support examples per class using $K \in \{1,2,3,5\}$.
As shown in Figure~\ref{fig:further_analysis}(a), \vicod{} outperforms KNN, Support LR, and FEAT across all evaluated support sizes.
Its patient-level Macro-F1 increases from \textbf{81.73\%} at 1-shot to \textbf{88.24\%} at 3-shot, and plateaus at 88.19\% under 5-shot support.
These results demonstrate that while \vicod{} effectively leverages additional support examples, its performance saturates once sufficient support context ($K=3$) is provided.

\paragraph{Number of Images per Patient.}
To evaluate how image quantity affects patient-level diagnosis, we limit the maximum number of images aggregated per patient to $L\in\{1,2,4,8\}$.
As illustrated in Figure~\ref{fig:further_analysis}(b), integrating more images consistently enhances performance in both the few-shot and long-tailed settings.
Specifically, in the few-shot scenario, the Macro-F1 score increases from \textbf{71.45\%} with a single image to \textbf{85.73\%} when all available images are utilized.
Similarly, under the long-tailed setting, the overall Macro-F1 improves from \textbf{59.08\%} to \textbf{72.50\%}, while the tail-class (CSCR) F1 score surges from \textbf{30.96\%} to \textbf{50.00\%}.
These findings confirm that aggregating multiple FFA images yields complementary evidence, thereby robustly improving patient-level diagnosis across diverse diagnostic settings.

\section{Conclusion}
\label{sec:conclusion}

We introduced \vicod{}, a visual in-context learning framework that jointly encodes a query image and labeled support cases into a unified episodic context.
At inference, \vicod{} instantiates this context with reference cases from an updatable external cohort, allowing newly available clinical evidence to inform predictions without parameter optimization.
On the FFA cohort, \vicod{} achieved the highest patient-level Macro-F1 among the evaluated methods in the long-tailed setting while substantially improving recognition of the tail class.
It also consistently outperformed the evaluated few-shot baselines in base-to-novel diagnosis.
Ablation results further showed that the performance gains depend on the effective use of support--label context rather than on frozen image representations alone.
These findings highlight the potential of visual ICL for ophthalmic diagnosis using external clinical evidence without retraining.

\section*{Ethical Statement}
This study was approved by the Human Research Ethics Committee of the Second Affiliated Hospital, Zhejiang University School of Medicine, under Approval No. (2026)-0679, and the requirement for informed consent was waived. All in-house clinical data were de-identified before analysis.

\FloatBarrier
\bibliography{references}

@article{gulshan2016development,
  title={Development and validation of a deep learning algorithm for detection of diabetic retinopathy in retinal fundus photographs},
  author={Gulshan, Varun and Peng, Lily and Coram, Marc and Stumpe, Martin C and Wu, Derek and Narayanaswamy, Arunachalam and Venugopalan, Subhashini and Widner, Kasumi and Madams, Tom and Cuadros, Jorge and others},
  journal={JAMA},
  volume={316},
  number={22},
  pages={2402--2410},
  year={2016},
  publisher={American Medical Association}
}

@article{ting2017development,
  title={Development and validation of a deep learning system for diabetic retinopathy and related eye diseases using retinal images from multiethnic populations with diabetes},
  author={Ting, Daniel Shu Wei and Cheung, Carol Yim-Lui and Lim, Gilbert and Tan, Gavin Siew Wei and Quang, Nguyen D and Gan, Alfred and Hamzah, Haslina and Garcia-Franco, Renata and Yeo, Ian Yew San and Lee, Shu Yen and others},
  journal={JAMA},
  volume={318},
  number={22},
  pages={2211--2223},
  year={2017},
  publisher={American Medical Association}
}

@article{zhou2023retfound,
  title={A foundation model for generalizable disease detection from retinal images},
  author={Zhou, Yukun and Chia, Mark A and Wagner, Siegfried K and Ayhan, Murat S and Williamson, Dominic J and Struyven, Robbert R and Liu, Timing and Xu, Moucheng and Lozano, Mateo G and Woodward-Court, Peter and others},
  journal={Nature},
  volume={622},
  number={7981},
  pages={156--163},
  year={2023},
  publisher={Nature Publishing Group UK London}
}

@inproceedings{chen2023medmae,
  title={Masked image modeling advances 3D medical image analysis},
  author={Chen, Zekai and Agarwal, Devansh and Aggarwal, Kshitij and Safta, Wiem and Balan, Mariann Micsinai and Brown, Kevin},
  booktitle={Proceedings of the IEEE/CVF Winter Conference on Applications of Computer Vision (WACV)},
  pages={1970--1980},
  year={2023}
}

@article{ghassemi2021false,
  title={The false hope of current approaches to explainable artificial intelligence in health care},
  author={Ghassemi, Marzyeh and Oakden-Rayner, Luke and Beam, Andrew L},
  journal={The Lancet Digital Health},
  volume={3},
  number={11},
  pages={e745--e750},
  year={2021},
  publisher={Elsevier}
}

@article{kelly2022challenges,
  title={Radiology artificial intelligence: a systematic review and evaluation of methods (RAISE)},
  author={Kelly, Brendan S and Judge, Conor and Bollard, Stephanie M and Clifford, Simon M and Healy, Gerard M and Aziz, Awsam and Mathur, Prateek and Islam, Shah and Yeom, Kristen W and Lawlor, Aonghus and Killeen, Ronan P},
  journal={European Radiology},
  volume={32},
  number={11},
  pages={7998--8007},
  year={2022},
  publisher={Springer}
}

@inproceedings{lin2017focal,
  title={Focal loss for dense object detection},
  author={Lin, Tsung-Yi and Goyal, Priya and Girshick, Ross and He, Kaiming and Doll{\'a}r, Piotr},
  booktitle={Proceedings of the IEEE international conference on computer vision},
  pages={2980--2988},
  year={2017}
}

@inproceedings{cao2019learning,
  title={Learning imbalanced datasets with label-distribution-aware margin loss},
  author={Cao, Kaidi and Wei, Colin and Gaidon, Adrien and Arechiga, Nikos and Ma, Tengyu},
  booktitle={Advances in Neural Information Processing Systems},
  volume={32},
  pages={1565--1576},
  year={2019}
}

@article{buda2018systematic,
  title={A systematic study of the class imbalance problem in convolutional neural networks},
  author={Buda, Mateusz and Maki, Atsuto and Mazurowski, Maciej A},
  journal={Neural Networks},
  volume={106},
  pages={249--259},
  year={2018},
  publisher={Elsevier}
}

@article{tajbakhsh2016convolutional,
  title={Convolutional neural networks for medical image analysis: Full training or fine tuning?},
  author={Tajbakhsh, Nima and Shin, Jae Y and Gurudu, Suryakanth R and Hurst, R Todd and Kendall, Christopher B and Gotway, Michael B and Liang, Jianming},
  journal={IEEE Transactions on Medical Imaging},
  volume={35},
  number={5},
  pages={1299--1312},
  year={2016},
  publisher={IEEE}
}

@inproceedings{kang2020decoupling,
  title={Decoupling representation and classifier for long-tailed recognition},
  author={Kang, Bingyi and Xie, Saining and Rohrbach, Marcus and Yan, Zhicheng and Gordo, Albert and Feng, Jiashi and Kalantidis, Yannis},
  booktitle={International Conference on Learning Representations},
  year={2020}
}

@article{kirkpatrick2017overcoming,
  title={Overcoming catastrophic forgetting in neural networks},
  author={Kirkpatrick, James and Pascanu, Razvan and Rabinowitz, Neil and Veness, Joel and Desjardins, Guillaume and Rusu, Andrei A and Milan, Kieran and Quan, John and Ramalho, Tiago and Grabska-Barwinska, Agnieszka and others},
  journal={Proceedings of the national academy of sciences},
  volume={114},
  number={13},
  pages={3521--3526},
  year={2017},
  publisher={National Acad Sciences}
}

@inproceedings{brown2020language,
  title={Language models are few-shot learners},
  author={Brown, Tom and Mann, Benjamin and Ryder, Nick and Subbiah, Melanie and Kaplan, Jared D and Dhariwal, Prafulla and Neelakantan, Arvind and Shyam, Pranav and Sastry, Girish and Askell, Amanda and others},
  booktitle={Advances in Neural Information Processing Systems},
  volume={33},
  pages={1877--1901},
  year={2020}
}

@inproceedings{bar2022visual,
  title={Visual prompting via image inpainting},
  author={Bar, Amir and Gandelsman, Yossi and Darrell, Trevor and Globerson, Amir and Efros, Alexei},
  booktitle={Advances in Neural Information Processing Systems},
  volume={35},
  pages={25005--25017},
  year={2022}
}

@inproceedings{wang2023painter,
  title={Images speak in images: A generalist painter for in-context visual learning},
  author={Wang, Xinlong and Wang, Wen and Cao, Yue and Shen, Chunhua and Huang, Tiejun},
  booktitle={Proceedings of IEEE/CVF CVPR},
  pages={6830--6839},
  year={2023}
}

@inproceedings{wang2023seggpt,
  title={{SegGPT}: Towards Segmenting Everything in Context},
  author={Wang, Xinlong and Zhang, Xiaosong and Cao, Yue and Wang, Wen and Shen, Chunhua and Huang, Tiejun},
  booktitle={Proceedings of the IEEE/CVF International Conference on Computer Vision},
  pages={1130--1140},
  year={2023}
}

@article{qiu2024visionfm,
  title   = {Development and Validation of a Multimodal Multitask Vision Foundation Model for Generalist Ophthalmic Artificial Intelligence},
  author  = {Qiu, Jianing and Wu, Jian and Wei, Hao and Shi, Peilun
             and Zhang, Minqing and Sun, Yunyun and Li, Lin and others},
  journal = {NEJM AI},
  volume  = {1},
  number  = {12},
  pages   = {AIoa2300221},
  year    = {2024},
  doi     = {10.1056/AIoa2300221}
}

@inproceedings{zhang2024instruct,
  author    = {Zhang, Jiahao and Wang, Bowen and Li, Liangzhi and
               Nakashima, Yuta and Nagahara, Hajime},
  title     = {Instruct Me More! Random Prompting for Visual In-Context Learning},
  booktitle = {Proceedings of the IEEE/CVF Winter Conference on Applications
               of Computer Vision},
  pages     = {2597--2606},
  year      = {2024}
}

@inproceedings{butoi2023universeg,
  author    = {Butoi, Victor Ion and Ortiz, Jose Javier Gonzalez and
               Ma, Tianyu and Sabuncu, Mert R. and Guttag, John and
               Dalca, Adrian V.},
  title     = {{UniverSeg}: Universal Medical Image Segmentation},
  booktitle = {Proceedings of the IEEE/CVF International Conference on
               Computer Vision},
  pages     = {21438--21451},
  year      = {2023}
}

@inproceedings{hu2024iclsam,
  author    = {Hu, Jiesi and Shang, Yang and Yang, Yanwu and Guo, Xutao and
               Peng, Hanyang and Ma, Ting},
  title     = {{ICL-SAM}: Synergizing In-Context Learning Model and {SAM} in
               Medical Image Segmentation},
  booktitle = {Proceedings of the 7th International Conference on Medical
               Imaging with Deep Learning},
  series    = {Proceedings of Machine Learning Research},
  volume    = {250},
  pages     = {641--656},
  publisher = {PMLR},
  year      = {2024}
}

@inproceedings{shi2021unseen,
  title={Unseen Disease Detection for Deep Learning Interpretation of Chest X-rays},
  author={Shi, Siyu and Malhi, Ishaan and Tran, Kevin and Ng, Andrew Y. and Rajpurkar, Pranav},
  booktitle={Proceedings of the Fourth Conference on Medical Imaging with Deep Learning},
  series={Proceedings of Machine Learning Research},
  volume={143},
  pages={699--712},
  year={2021},
  publisher={PMLR}
}

@article{li2023clinical,
  title={Artificial Intelligence in Ophthalmology: The Path to the Real-World Clinic},
  author={Li, Zhongwen and Wang, Lei and Wu, Xuefang and Jiang, Jiewei
          and Qiang, Wei and Xie, He and Zhou, Hongjian and Wu, Shanjun
          and Shao, Yi and Chen, Wei},
  journal={Cell Reports Medicine},
  volume={4},
  number={7},
  pages={101095},
  year={2023},
  doi={10.1016/j.xcrm.2023.101095}
}

@article{shi2025eyeclip,
  title={A Multimodal Visual-Language Foundation Model for Computational Ophthalmology},
  author={Shi, Danli and Zhang, Weiyi and Yang, Jiancheng and Huang, Siyu
          and Chen, Xiaolan and Xu, Pusheng and Jin, Kai and Lin, Shan
          and Wei, Jin and Yusufu, Mayinuer and others},
  journal={npj Digital Medicine},
  volume={8},
  pages={381},
  year={2025},
  doi={10.1038/s41746-025-01772-2}
}

@inproceedings{jia2022vpt,
  title={Visual Prompt Tuning},
  author={Jia, Menglin and Tang, Luming and Chen, Bor-Chun
          and Cardie, Claire and Belongie, Serge and Hariharan, Bharath
          and Lim, Ser-Nam},
  booktitle={European Conference on Computer Vision},
  pages={709--727},
  year={2022}
}

@inproceedings{long2022retrieval,
  title={Retrieval Augmented Classification for Long-Tail Visual Recognition},
  author={Long, Alexander and Yin, Wei and Ajanthan, Thalaiyasingam
          and Nguyen, Vu and Purkait, Pulak and Garg, Ravi and Blair, Alan
          and Shen, Chunhua and van den Hengel, Anton},
  booktitle={Proceedings of IEEE/CVF CVPR},
  pages={6959--6969},
  year={2022}
}

@inproceedings{chen2021metabaseline,
  title={{Meta-Baseline}: Exploring Simple Meta-Learning for Few-Shot Learning},
  author={Chen, Yinbo and Liu, Zhuang and Xu, Huijuan
          and Darrell, Trevor and Wang, Xiaolong},
  booktitle={Proceedings of the IEEE/CVF International Conference on Computer Vision},
  pages={9062--9071},
  year={2021}
}

@inproceedings{ye2020feat,
  title={Few-Shot Learning via Embedding Adaptation with Set-to-Set Functions},
  author={Ye, Han-Jia and Hu, Hexiang and Zhan, De-Chuan and Sha, Fei},
  booktitle={Proceedings of IEEE/CVF CVPR},
  pages={8808--8817},
  year={2020}
}

@article{cover1967nearest,
  title={Nearest Neighbor Pattern Classification},
  author={Cover, Thomas M. and Hart, Peter E.},
  journal={IEEE Transactions on Information Theory},
  volume={13},
  number={1},
  pages={21--27},
  year={1967},
  doi={10.1109/TIT.1967.1053964}
}

@inproceedings{snell2017prototypical,
  title={Prototypical Networks for Few-Shot Learning},
  author={Snell, Jake and Swersky, Kevin and Zemel, Richard S.},
  booktitle={Advances in Neural Information Processing Systems},
  volume={30},
  pages={4077--4087},
  year={2017}
}

@inproceedings{tian2020rethinking,
  title={Rethinking Few-Shot Image Classification:
         A Good Embedding Is All You Need?},
  author={Tian, Yonglong and Wang, Yue and Krishnan, Dilip
          and Tenenbaum, Joshua B. and Isola, Phillip},
  booktitle={Computer Vision -- ECCV 2020},
  series={Lecture Notes in Computer Science},
  volume={12359},
  pages={266--282},
  publisher={Springer},
  year={2020},
  doi={10.1007/978-3-030-58568-6_16}
}

@inproceedings{finn2017maml,
  title     = {Model-Agnostic Meta-Learning for Fast Adaptation of Deep Networks},
  author    = {Finn, Chelsea and Abbeel, Pieter and Levine, Sergey},
  booktitle = {Proceedings of the 34th International Conference on Machine Learning},
  series    = {Proceedings of Machine Learning Research},
  volume    = {70},
  pages     = {1126--1135},
  year      = {2017},
  publisher = {PMLR}
}

@inproceedings{mishra2018snail,
  title     = {A Simple Neural Attentive Meta-Learner},
  author    = {Mishra, Nikhil and Rohaninejad, Mostafa and Chen, Xi and Abbeel, Pieter},
  booktitle = {International Conference on Learning Representations},
  year      = {2018}
}

@inproceedings{han2023e2vpt,
  author    = {Han, Cheng and Wang, Qifan and Cui, Yiming and Cao, Zhiwen and Wang, Wenguan and Qi, Siyuan and Liu, Dongfang},
  title     = {{E$^2$VPT}: An Effective and Efficient Approach for Visual Prompt Tuning},
  booktitle = {Proceedings of the IEEE/CVF International Conference on Computer Vision},
  pages     = {17491--17502},
  year      = {2023}
}

@inproceedings{han2024facing,
  author    = {Han, Cheng and Wang, Qifan and Cui, Yiming and Wang, Wenguan and Huang, Lifu and Qi, Siyuan and Liu, Dongfang},
  title     = {Facing the Elephant in the Room: Visual Prompt Tuning or Full Finetuning?},
  booktitle = {International Conference on Learning Representations},
  year      = {2024}
}

@inproceedings{wang2023dnc,
  author    = {Wang, Wenguan and Han, Cheng and Zhou, Tianfei and Liu, Dongfang},
  title     = {Visual Recognition with Deep Nearest Centroids},
  booktitle = {International Conference on Learning Representations},
  year      = {2023}
}

@inproceedings{zhou2022prototype,
  author    = {Zhou, Tianfei and Wang, Wenguan and Konukoglu, Ender and Van Gool, Luc},
  title     = {Rethinking Semantic Segmentation: A Prototype View},
  booktitle = {Proceedings of IEEE/CVF CVPR},
  pages     = {2582--2593},
  year      = {2022}
}

@inproceedings{liang2022gmmseg,
  author    = {Liang, Chen and Wang, Wenguan and Miao, Jiaxu and Yang, Yi},
  title     = {{GMMSeg}: Gaussian Mixture Based Generative Semantic Segmentation Models},
  booktitle = {Advances in Neural Information Processing Systems},
  volume    = {35},
  pages     = {31360--31375},
  year      = {2022}
}

@inproceedings{ding2024clusteringmedical,
  author    = {Ding, Yuhang and Li, Liulei and Wang, Wenguan and Yang, Yi},
  title     = {Clustering Propagation for Universal Medical Image Segmentation},
  booktitle = {Proceedings of IEEE/CVF CVPR},
  pages     = {3357--3369},
  year      = {2024}
}

@article{qu2026dist,
  author    = {Qu, Hongyu and Shu, Xiangbo and Yan, Rui and Gao, Hailiang and Wang, Wenguan and Tang, Jinhui},
  title     = {Spatio-Temporal Decoupled Knowledge Compensator for Few-Shot Action Recognition},
  journal   = {IEEE Transactions on Pattern Analysis and Machine Intelligence},
  volume    = {48},
  number    = {7},
  pages     = {7954--7968},
  year      = {2026}
}

@inproceedings{cai2026beyondfrequency,
  author    = {Cai, Xinhao and Li, Liulei and Pei, Gensheng and Chen, Tao and Pan, Jinshan and Yao, Yazhou and Wang, Wenguan},
  title     = {Unbiased Object Detection Beyond Frequency with Visually Prompted Image Synthesis},
  booktitle = {International Conference on Learning Representations},
  year      = {2026}
}

@inproceedings{fan2025mapinstructor,
  author    = {Fan, Sheng and Liu, Rui and Wang, Wenguan and Yang, Yi},
  title     = {Scene Map-based Prompt Tuning for Navigation Instruction Generation},
  booktitle = {Proceedings of IEEE/CVF CVPR},
  pages     = {6898--6908},
  year      = {2025}
}

@article{lu2022relational,
  author    = {Lu, Xiankai and Wang, Wenguan and Shen, Jianbing and Crandall, David J. and Van Gool, Luc},
  title     = {Segmenting Objects From Relational Visual Data},
  journal   = {IEEE Transactions on Pattern Analysis and Machine Intelligence},
  volume    = {44},
  number    = {11},
  pages     = {7885--7897},
  year      = {2022}
}

@inproceedings{chen2024neuralclustering,
  author    = {Chen, Guikun and Li, Xia and Yang, Yi and Wang, Wenguan},
  title     = {Neural Clustering Based Visual Representation Learning},
  booktitle = {Proceedings of IEEE/CVF CVPR},
  pages     = {5714--5725},
  year      = {2024}
}

@inproceedings{qu2025cluspro,
  author    = {Qu, Hongyu and Wei, Jianan and Shu, Xiangbo and Wang, Wenguan},
  title     = {Learning Clustering-based Prototypes for Compositional Zero-Shot Learning},
  booktitle = {International Conference on Learning Representations},
  year      = {2025}
}

@inproceedings{wu2025logiczsl,
  author    = {Wu, Peng and Lu, Xiankai and Hu, Hao and Xian, Yongqin and Shen, Jianbing and Wang, Wenguan},
  title     = {{LOGICZSL}: Exploring Logic-induced Representation for Compositional Zero-shot Learning},
  booktitle = {Proceedings of IEEE/CVF CVPR},
  pages     = {30301--30311},
  year      = {2025}
}

@inproceedings{lu2020episodic,
  author    = {Lu, Xiankai and Wang, Wenguan and Danelljan, Martin and Zhou, Tianfei and Shen, Jianbing and Van Gool, Luc},
  title     = {Video Object Segmentation with Episodic Graph Memory Networks},
  booktitle = {European Conference on Computer Vision},
  pages     = {661--679},
  year      = {2020}
}

@inproceedings{liu2026sinktrack,
  author    = {Liu, Xu and Chen, Guikun and Wang, Wenguan},
  title     = {{SinkTrack}: Attention Sink based Context Anchoring for Large Language Models},
  booktitle = {International Conference on Learning Representations},
  year      = {2026}
}

@inproceedings{10385698,
  author    = {Zhao, Liang and Jia, Chaoran and Shao, Yu and Gang, Zhanxin and Lin, Rui and Ma, Ruixin},
  title     = {Enhancing Longitudinal Medical Image Segmentation through Spatial-temporal Fusion},
  booktitle = {2023 IEEE International Conference on Bioinformatics and Biomedicine (BIBM)},
  year      = {2023},
  pages     = {1740--1745},
  doi       = {10.1109/BIBM58861.2023.10385698}
}

@inproceedings{zhao2025mtms,
  author    = {Zhao, Liang and Wang, Xinyu and Shao, Yu and Wang, Yang and Liu, Zhuo},
  title     = {{MTMS}: a Multi-Modal {MRI} Synthesis Model Via Multi-Task Learning},
  booktitle = {2025 IEEE International Conference on Bioinformatics and Biomedicine (BIBM)},
  pages     = {3303--3308},
  year      = {2025}
}

@inproceedings{xu2025echogpt,
  author    = {Xu, Bo and Zhu, Quanhao and Zhang, Qingchen and Wang, Mengmeng and Zhao, Liang and Lin, Hongfei and Ren, Jing and Xia, Feng},
  title     = {{EchoGPT}: An Interactive Cardiac Function Assessment Model for Echocardiogram Videos},
  booktitle = {IJCAI},
  pages     = {7858--7866},
  year      = {2025}
}

\clearpage
\section*{Supplementary Material}

This supplementary material provides additional dataset descriptions,
experimental protocols, implementation details, and metric definitions that
complement the main paper.

\appendix
\setcounter{table}{0}
\setcounter{figure}{0}
\setcounter{equation}{0}
\renewcommand{\theequation}{S\arabic{equation}}
\renewcommand{\thetable}{S\arabic{table}}
\renewcommand{\thefigure}{S\arabic{figure}}

\section{Dataset Details}
\label{sec:appendix_datasets}

The dataset acquisition and annotation procedures are described in the main paper. The in-house cohort consists of retrospective multi-frame FFA images acquired at a single tertiary hospital from November 2020 to November 2025 using a Heidelberg SPECTRALIS HRA system. Here, we provide detailed disease-category statistics and representative FFA examples.
\subsection{Disease Categories}
\label{sec:appendix_categories}

Table~\ref{tab:appendix_category_statistics} summarizes the
nine disease categories included in at least one of the two main experiments.
The counts are computed before experiment-specific partitioning. Categories not
used by either experiment are omitted; therefore, the displayed counts do not
sum to the full dataset. A patient may contain multiple FFA images.

\begin{table}[H]
\centering
\footnotesize
\setlength{\tabcolsep}{1pt}
\renewcommand{\arraystretch}{1.05}
\begin{tabular}{@{}p{0.63\columnwidth}c@{}}
\toprule
\textbf{Disease category} &
\textbf{Patients/FFA images} \\
\midrule
Diabetic Retinopathy (DR) & 2,030 / 21,530 \\
Maculopathy (Mac) & 725 / 6,206 \\
Central Serous Chorioretinopathy (CSCR) & 130 / 1,142 \\
Optic Neuropathy (ON) & 313 / 3,005 \\
Central Retinal Artery Occlusion (CRAO) & 83 / 777 \\
Retinitis Pigmentosa (RP) & 31 / 290 \\
Tumor & 9 / 81 \\
Buried Optic Disc Drusen (BODD) & 7 / 57 \\
Central Retinal Vein Occlusion (CRVO) & 726 / 7,218 \\
\bottomrule
\end{tabular}
\caption{Patient and FFA-image counts for the nine disease
categories included in the two main experiments, computed before
experiment-specific partitioning.}
\label{tab:appendix_category_statistics}
\end{table}

\begin{figure*}[t]
\centering
\includegraphics[width=0.94\textwidth]{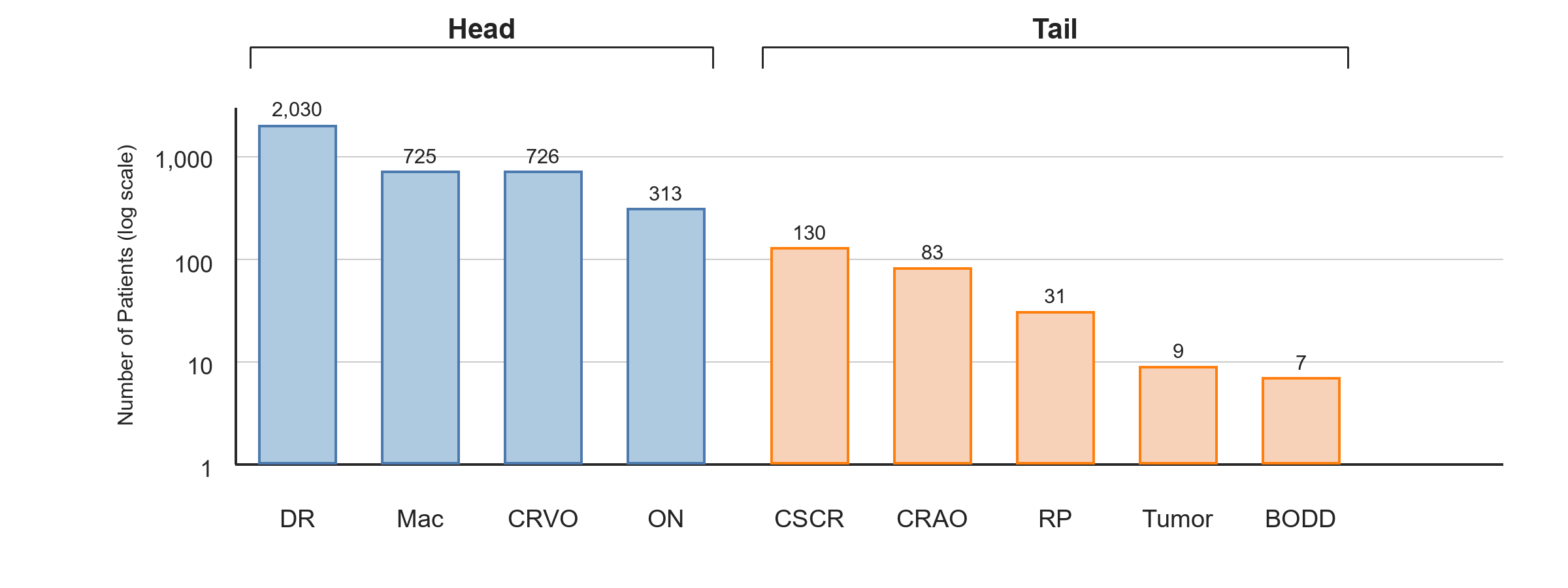}
\caption{Patient-count distribution
across the nine disease categories used in the two main experiments. Pastel
blue and orange bars denote the Head (DR, Mac, CRVO, and ON) and Tail (CSCR,
CRAO, RP, Tumor, and BODD) groups, respectively.}
\label{fig:appendix_category_distribution}
\end{figure*}

\subsection{Representative FFA Images}

\begin{figure*}[t]
\centering
\begin{minipage}[t]{0.19\textwidth}
\centering
\includegraphics[width=\linewidth]{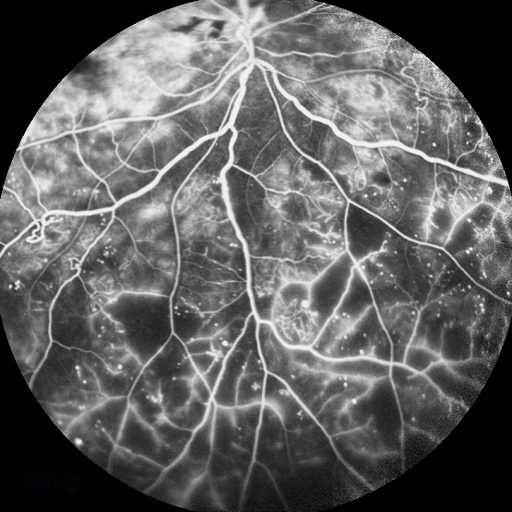}\\[-2pt]
\footnotesize (a) DR
\end{minipage}\hfill
\begin{minipage}[t]{0.19\textwidth}
\centering
\includegraphics[width=\linewidth]{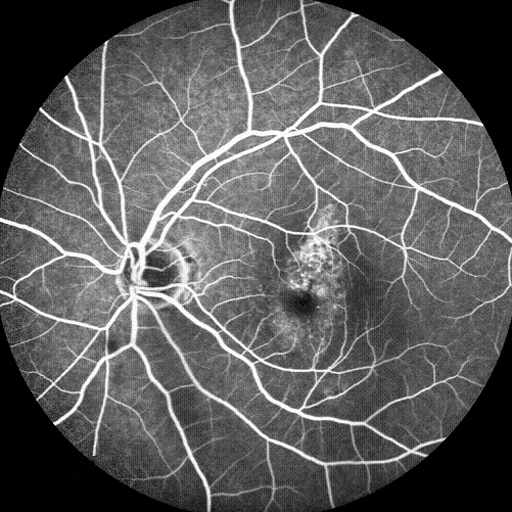}\\[-2pt]
\footnotesize (b) Mac
\end{minipage}\hfill
\begin{minipage}[t]{0.19\textwidth}
\centering
\includegraphics[width=\linewidth]{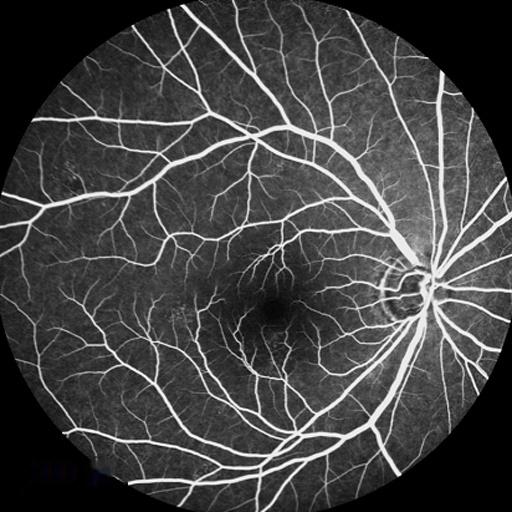}\\[-2pt]
\footnotesize (c) CSCR
\end{minipage}\hfill
\begin{minipage}[t]{0.19\textwidth}
\centering
\includegraphics[width=\linewidth]{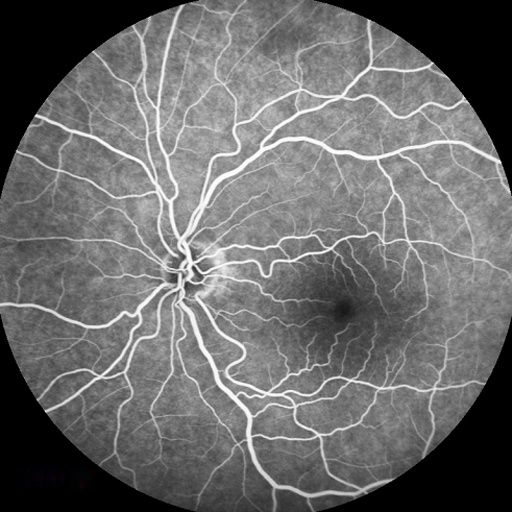}\\[-2pt]
\footnotesize (d) ON
\end{minipage}\hfill
\begin{minipage}[t]{0.19\textwidth}
\centering
\includegraphics[width=\linewidth]{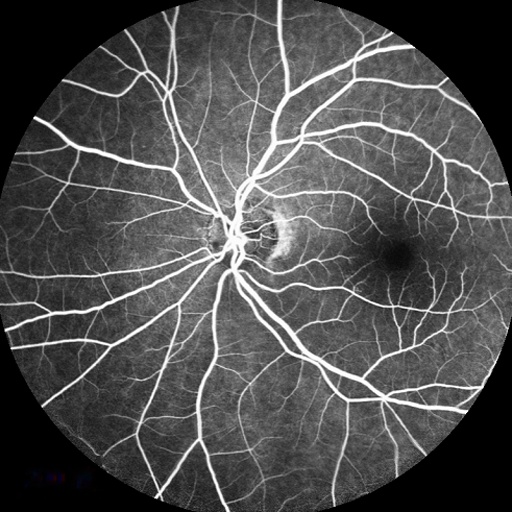}\\[-2pt]
\footnotesize (e) CRAO
\end{minipage}

\par\vspace{4pt}

\begin{minipage}[t]{0.19\textwidth}
\centering
\includegraphics[width=\linewidth]{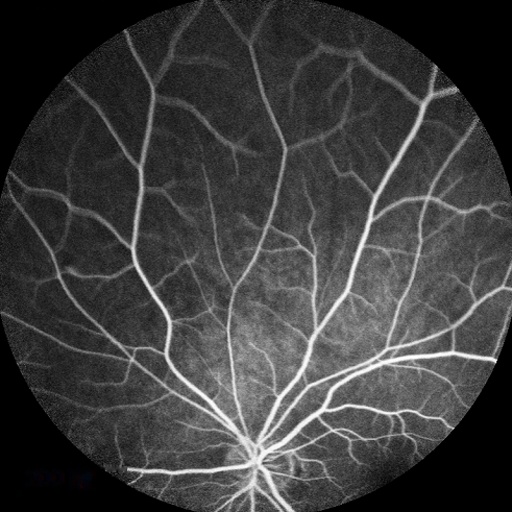}\\[-2pt]
\footnotesize (f) RP
\end{minipage}\hfill
\begin{minipage}[t]{0.19\textwidth}
\centering
\includegraphics[width=\linewidth]{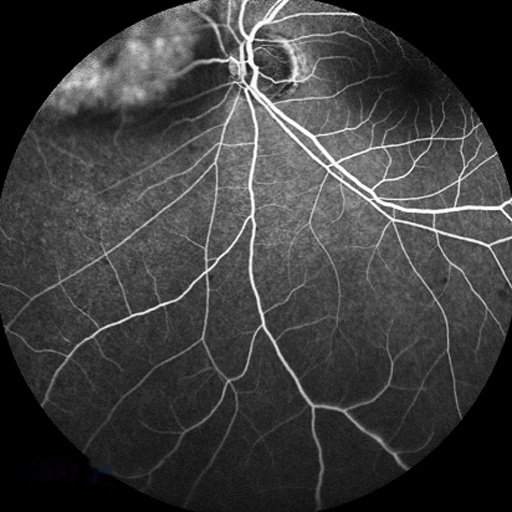}\\[-2pt]
\footnotesize (g) Tumor
\end{minipage}\hfill
\begin{minipage}[t]{0.19\textwidth}
\centering
\includegraphics[width=\linewidth]{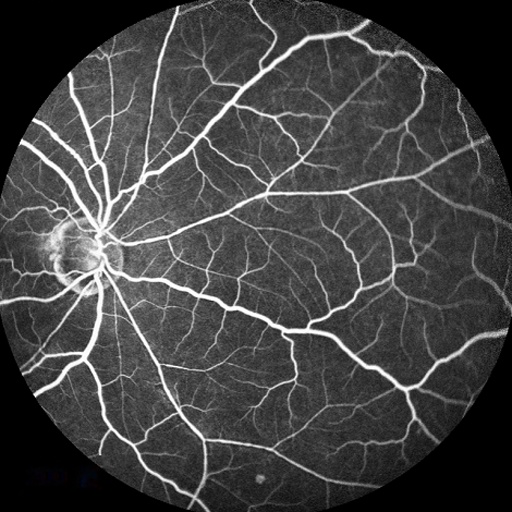}\\[-2pt]
\footnotesize (h) Tumor
\end{minipage}\hfill
\begin{minipage}[t]{0.19\textwidth}
\centering
\includegraphics[width=\linewidth]{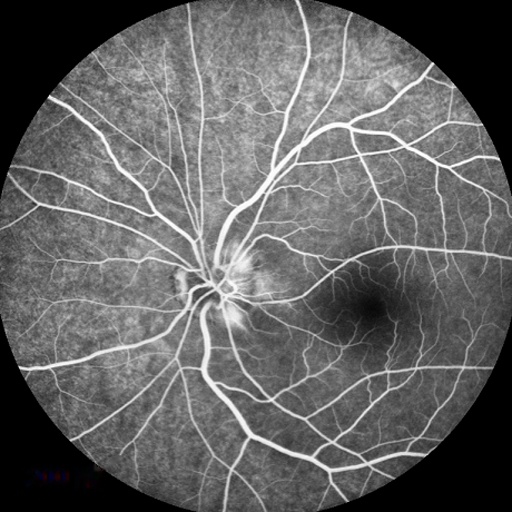}\\[-2pt]
\footnotesize (i) BODD
\end{minipage}
\hfill
\begin{minipage}[t]{0.19\textwidth}
\centering
\includegraphics[width=\linewidth]{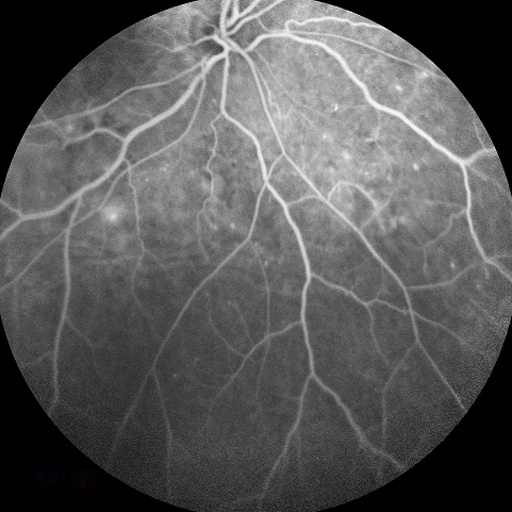}\\[-2pt]
\footnotesize (j) CRVO
\end{minipage}

\caption{Representative FFA images from the nine disease
categories used in the two main experiments. Panels (a)--(g), (i), and (j)
correspond to DR, Mac, CSCR, ON, CRAO, RP, Tumor, BODD, and CRVO, respectively.
Panels (g) and (h) show two representative examples from the Tumor category.}
\label{fig:appendix_ffa_categories}
\end{figure*}

Figure~\ref{fig:appendix_ffa_categories} presents representative
FFA-image examples from the nine disease categories.

\lstdefinestyle{logicsegstyle}{
    language=Python,
    commentstyle=\color{black}\itshape,
    keywordstyle=\color{black}\bfseries,
    morekeywords={def, for, in, return},
    emph={forward_pass, train_step, inference, encoder, proj, transformer,
        head, focal_loss, cat, ones_like, argmax, gather, backward, step,
        one_hot},
    emphstyle=\color{black}\bfseries,
    basicstyle=\ttfamily\footnotesize,
    breaklines=true,
    captionpos=b,
    keepspaces=true,
    showspaces=false,
    showstringspaces=false,
    showtabs=false,
    tabsize=4,
    frame=tb,
    rulecolor=\color{black},
    xleftmargin=0pt,
    xrightmargin=0pt,
    framexleftmargin=0pt,
    framexrightmargin=0pt,
}
\lstset{style=logicsegstyle}

\section{Pseudo Code}
To facilitate a comprehensive understanding of the proposed episodic visual in-context learning framework, we provide PyTorch-like pseudo code in Listing~\ref{alg:vicod}.

\begin{lstlisting}[
    caption={PyTorch-like pseudo code of VICOD.},
    label={alg:vicod}
]
# z_S/z_Q: cached VisionFM features
# N: number of episode-local classes
def VICOD(z_S, y_S, z_Q, N):
    # Project features and local labels
    v_S, v_Q = x_proj(z_S), x_proj(z_Q)
    y_S_onehot = one_hot(y_S, N).float()
    # Zero-pad to the trained label input width
    y_S_onehot = pad_to_label_dim(y_S_onehot)
    e_S = y_proj(y_S_onehot)

    # Construct support and masked query
    e_Q = y_proj(-ones_like(y_S_onehot[:, :1]))
    t_S = cat([v_S, e_S], -1)
    t_Q = cat([v_Q, e_Q], -1)

    # Predict the query from its context
    seq = cat([t_S, t_Q], 1)
    h_Q = transformer(seq)[:, -1]
    # Exclude unused slots before softmax
    return head(h_Q)[:, :N]

# Local target, global disease class weight
loss = weighted_focal(
    VICOD(...), y_Q,
    alpha=class_weights[y_Q_global], gamma=2)

# Map prediction to a disease label
y_global = g_map[argmax(VICOD(...), dim=-1)]
\end{lstlisting}

Here, $N$ denotes the number of episode-local classes, as in the main paper.
Label inputs are aligned with the trained projection, and only the $N$
active output logits participate in softmax.

\section{Experimental Details}
\label{sec:appendix_experimental_details}

\subsection{Image Preprocessing and Feature Extraction}
\label{sec:appendix_feature_extraction}

Each FFA image is converted to RGB and resized directly to $224\times224$
pixels using bicubic interpolation. The image tensor is normalized using the
FFA-specific channel statistics
\begin{equation}
\begin{aligned}
\boldsymbol{\mu}
&=(0.20204870,\,0.20205145,\,0.20201068),\\
\boldsymbol{\sigma}
&=(0.17406046,\,0.17404206,\,0.17401208).
\end{aligned}
\label{eq:appendix_ffa_normalization}
\end{equation}
We use the FFA-specific VisionFM checkpoint~\citep{qiu2024visionfm} with a
ViT-Base architecture and $16\times16$ patches. Given the final-layer token
sequence, the class token is discarded and the remaining patch tokens are
averaged. {Let $P=196$ denote the number of patch tokens:}
\begin{equation}
\mathbf{z}
=
{\frac{1}{P}\sum_{j=1}^{P}\mathbf{h}_{j}},
\qquad
\mathbf{z}\in\mathbb{R}^{768},
\label{eq:appendix_mean_patch_pooling}
\end{equation}
where $\mathbf{h}_{j}$ denotes the $j$-th final-layer patch token. The resulting
768-dimensional representation is cached before episodic training. The visual
encoder remains frozen, and no additional feature normalization is applied.

{
\subsection{Detailed Patient-Level Splits}
\label{sec:appendix_splits}

\paragraph{Few-Shot Diagnosis.}
The mutually disjoint base, validation, and novel label sets contain 3,198
patients with 31,883 images, 114 patients with 1,067 images, and 16 patients
with 138 images, respectively. At the category level, the base set contains DR
(2,030 patients / 21,530 images), Mac (725 / 6,206), CSCR (130 / 1,142), and
ON (313 / 3,005). The validation set contains CRAO (83 / 777) and RP (31 /
290). The novel test set contains Tumor (9 / 81) and BODD (7 / 57). Within
validation and test episodes, support and query samples are drawn from the
corresponding label set while remaining patient-disjoint inside every episode.
Tumor and BODD were selected as the novel classes because they were the only
two categories with fewer than ten patients in the in-house cohort.

\paragraph{Long-Tailed Diagnosis.}
For DR, the training, validation, and test partitions contain 1,218, 406, and
406 patients, corresponding to 12,869, 4,327, and 4,334 images. The respective
counts are 436, 145, and 145 patients (4,330, 1,416, and 1,472 images) for
CRVO, and 188, 63, and 62 patients (1,809, 619, and 577 images) for ON. For
the tail class CSCR, 10 patients with 97 images form the training subset, 68
patients with 597 images form the external cohort, and 26 patients
each form the validation and test subsets, containing 221 and 227 images,
respectively. The training, external, validation, and test cohorts contain
1,852, 68, 640, and 639 patients, with 19,105, 597, 6,583, and 6,610 images.
Patients in the external cohort do not contribute to gradient-based optimization.
}

{
\subsection{Episode Sampling and Patient-Level Isolation}
\label{sec:appendix_episode_construction}

During training, eligible support patients are sampled first for each
category, followed by one image from each selected patient, and training
contexts are resampled across epochs. At validation and test time, support
selection is query-conditioned. All images associated with the query
patient are excluded from the eligible support pool. For each candidate
class, we rank eligible reference images by cosine similarity to the
query in the frozen VisionFM feature space and select the top-$K$
eligible examples. Support cases within an episode are drawn from
distinct patients whenever sufficient eligible patients are available.
The resulting support context is fixed for each query and evaluation seed.
The candidate class set is specified by the evaluation task, independently
of the query's ground-truth label.
}

{
\subsection{Protocol Implementation Details}
\label{sec:appendix_protocols}

\paragraph{Long-Tailed Diagnosis.}
Training uses 4-way 5-shot episodes over DR, CRVO, ON, and CSCR. Training support and query images are drawn only from the training split.
For validation and test, query images are drawn from their respective
patient-disjoint partitions, and support cases are retrieved from the
external support cohort $\mathcal{D}_{\mathrm{ext}}$, which can include
training reference cases as described in the main paper and is augmented
with the additional CSCR cohort. Support selection follows the class-wise
cosine-similarity retrieval procedure above ($K=5$).
The additional CSCR cohort is excluded from parameter optimization.
Parametric baselines use only the training split.

The long-tailed linear baseline consists of one affine layer from the
768-dimensional VisionFM representation to four class logits and is trained
with cross-entropy. The MLP baselines project the 768-dimensional VisionFM
representation to a 512-dimensional hidden layer, followed by four output
logits, with a GELU activation and dropout of 0.2. We evaluate MLP variants
trained with cross-entropy, class-weighted focal loss~\citep{lin2017focal},
and LDAM-DRW~\citep{cao2019learning}. For LDAM-DRW, the maximum margin and
logit scale are 0.5 and 30, respectively. These parametric baselines use the same training
configuration as \vicod{}, but do not access patients in the external cohort.

\paragraph{Few-Shot Diagnosis.}
Meta-training uses 4-way 5-shot episodes over DR, Mac, CSCR, and ON. Validation
and final evaluation use 2-way 2-shot episodes over CRAO/RP and Tumor/BODD,
respectively. Support cases are retrieved from the corresponding label
space using class-wise cosine similarity. Within each episode, support
and query images originate from different patients. Model parameters are
not updated with validation or novel-class samples. The checkpoint with
the highest validation patient-level Macro-F1 is evaluated on the novel
classes.

For few-shot diagnosis, KNN~\citep{cover1967nearest},
Prototype~\citep{snell2017prototypical}, and Support Logistic
Regression~\citep{tian2020rethinking} operate on the support set of each
evaluation episode. KNN uses
one-nearest-neighbor classification with cosine similarity, Prototype uses the
mean support embedding of each class, and Support Logistic Regression fits a
linear classifier on the support set of the current episode.
Meta-Baseline~\citep{chen2021metabaseline} and FEAT~\citep{ye2020feat} are
trained on the base classes and selected using the disjoint validation classes.
All methods receive identical fixed support/query episodes for each seed and
use the same frozen VisionFM representations.
}

\subsection{Model and Optimization Configuration}
\label{sec:appendix_optimization}

Both experiments use the architecture and optimization
settings reported in the main paper. The same configuration
is used across experiments; only the disease categories, data
partitions, and episodic evaluation settings differ. We use
five fixed random seeds, 47--51, and select the checkpoint
with the highest validation patient-level Macro-F1.

{Both experiments use the class-weighted focal objective defined in the main
paper with $\gamma=2$.} If class $c$ contains $n_c$ training query images and
$n_{\max}=\max_c n_c$, its normalized square-root inverse-frequency weight is
\begin{equation}
\widetilde{\alpha}_c
=
\sqrt{\frac{n_{\max}}{n_c}},
\qquad
\alpha_c
=
\frac{\widetilde{\alpha}_c}
{\frac{1}{C}\sum_{j=1}^{C}\widetilde{\alpha}_j}.
\label{eq:appendix_class_weight}
\end{equation}

\subsection{Five-Seed Results}
\label{sec:appendix_seed_results}

Tables~\ref{tab:appendix_long_tail_seed_results} and
\ref{tab:appendix_few_shot_seed_results} report the five-seed results for
long-tailed and few-shot diagnosis, respectively.

\begin{table*}[!t]
\centering
\scriptsize
\setlength{\tabcolsep}{3pt}
\renewcommand{\arraystretch}{1.08}
\resizebox{\textwidth}{!}{%
\begin{tabular}{@{}lrrrrrrrr@{}}
\toprule
Seed &
CSCR Recall &
CSCR F1 &
Patient Macro-F1 &
Patient BAcc. &
Patient AUROC &
Image Macro-F1 &
Image BAcc. &
Image AUROC \\
\midrule
47 & 34.62 & 50.00 & 70.61 & 71.40 & 96.99 & 62.72 & 63.03 & 89.12 \\
48 & 42.31 & 48.89 & 71.30 & 72.88 & 96.56 & 60.24 & 62.05 & 90.87 \\
49 & 42.31 & 51.16 & 73.10 & 73.76 & 95.13 & 59.26 & 62.87 & 88.49 \\
50 & 34.62 & 48.65 & 72.68 & 70.55 & 94.39 & 59.28 & 62.56 & 89.19 \\
51 & 38.46 & 51.28 & 74.81 & 74.01 & 95.78 & 62.95 & 57.69 & 87.23 \\
Mean & 38.46 & 50.00 & 72.50 & 72.52 & 95.77 & 60.89 & 61.64 & 88.98 \\
\bottomrule
\end{tabular}
}
\caption{Five-seed long-tailed diagnosis results. All values
are percentages.}
\label{tab:appendix_long_tail_seed_results}
\end{table*}

\begin{table*}[!t]
\centering
\scriptsize
\setlength{\tabcolsep}{4pt}
\renewcommand{\arraystretch}{1.08}
\resizebox{\textwidth}{!}{%
\begin{tabular}{@{}lrrrrrr@{}}
\toprule
Seed &
Image Macro-F1 &
Image Accuracy &
Image AUROC &
Patient Macro-F1 &
Patient Accuracy &
Patient AUROC \\
\midrule
47 & 66.09 & 67.39 & 70.89 & 73.33 & 75.00 & 95.24 \\
48 & 76.77 & 77.54 & 87.13 & 93.73 & 93.75 & 93.65 \\
49 & 72.55 & 73.19 & 79.47 & 87.30 & 87.50 & 96.83 \\
50 & 81.77 & 81.88 & 87.65 & 93.73 & 93.75 & 98.41 \\
51 & 54.29 & 55.07 & 65.37 & 80.57 & 81.25 & 87.30 \\
Mean & 70.30 & 71.01 & 78.10 & 85.73 & 86.25 & 94.29 \\
\bottomrule
\end{tabular}
}
\caption{Five-seed few-shot diagnosis results. All values are
percentages.}
\label{tab:appendix_few_shot_seed_results}
\end{table*}

\subsection{Evaluation Metrics}
\label{sec:appendix_metrics}

\paragraph{Patient-Level Prediction.}
Each FFA image is evaluated as an independent query. For
patient-level evaluation, predictions from all query images sharing the same
\texttt{patient\_id} are averaged before computing patient-level metrics. Let
$\mathbf{s}_{p,i}\in\mathbb{R}^{C}$ denote the global class-logit vector for
image $i$ of patient $p$. The patient-level score and prediction are
\begin{equation}
\overline{\mathbf{s}}_p
=
\frac{1}{M_p}\sum_{i=1}^{M_p}\mathbf{s}_{p,i},
\qquad
\widehat{y}_p
=
\arg\max_c \overline{s}_{p,c},
\label{eq:appendix_patient_aggregation}
\end{equation}
where $M_p$ is the number of query images available for patient $p$. The
episode-local outputs are mapped back to global disease labels before
aggregation. {Patient-level AUROC is computed from the averaged
patient-level score vectors.}

{
\paragraph{Class-Wise and Macro-Averaged Metrics.}
For each class $c \in \{1,\ldots,C\}$, let $TP_c$, $FP_c$, and $FN_c$ denote the numbers of true
positives, false positives, and false negatives. Precision, recall, and F1 are
defined as
\begin{equation}
\mathrm{Prec}_c
=
\frac{TP_c}{TP_c+FP_c},
\label{eq:appendix_precision}
\end{equation}
\begin{equation}
\mathrm{Rec}_c
=
\frac{TP_c}{TP_c+FN_c},
\label{eq:appendix_recall}
\end{equation}
\begin{equation}
\mathrm{F1}_c
=
\frac{2\,\mathrm{Prec}_c\,\mathrm{Rec}_c}
{\mathrm{Prec}_c+\mathrm{Rec}_c}.
\label{eq:appendix_f1}
\end{equation}
For $C$ classes and $N_{\mathrm{eval}}$ evaluated samples, accuracy, Macro-F1,
and balanced accuracy are
\begin{equation}
\mathrm{Acc}
=
\frac{1}{N_{\mathrm{eval}}}\sum_{i=1}^{N_{\mathrm{eval}}}
\mathbb{I}\!\left(\widehat{y}_i=y_i\right),
\end{equation}
where $\widehat{y}_i$ and $y_i$ denote the predicted and ground-truth
labels of evaluated sample $i$, respectively.
\begin{equation}
\mathrm{Macro\mbox{-}F1}
=
\frac{1}{C}\sum_{c=1}^{C}\mathrm{F1}_c,
\label{eq:appendix_macro_f1}
\end{equation}
\begin{equation}
\mathrm{BAcc}
=
\frac{1}{C}\sum_{c=1}^{C}\mathrm{Rec}_c.
\label{eq:appendix_balanced_accuracy}
\end{equation}
}
For one-vs-rest evaluation, the macro-averaged area under the receiver operating
characteristic curve is
\begin{equation}
\mathrm{Macro\mbox{-}AUROC}
=
\frac{1}{C}\sum_{c=1}^{C}
\int_{0}^{1}
\mathrm{TPR}_c(u)\,
d\mathrm{FPR}_c(u).
\label{eq:appendix_macro_auroc}
\end{equation}

\FloatBarrier
\section{Additional Experiments}
\label{sec:appendix_additional_experiments}

\subsection{Comparison with the Same External Memory}
The parametric baselines in the main long-tailed experiment do not access
the external cohort. To examine performance when competing methods have
access to the same external memory, we additionally compare \vicod{} with
FEAT and Meta-Baseline under the long-tailed diagnosis setting.
Table~\ref{tab:appendix_same_memory} shows that \vicod{} achieves higher
CSCR F1, Macro-F1, and balanced accuracy than both support-conditioned
baselines.

\begin{table}[H]
\centering
\footnotesize
\setlength{\tabcolsep}{4pt}
\begin{tabular}{@{}lrrr@{}}
\toprule
Method & CSCR F1 & Macro-F1 & BAcc. \\
\midrule
FEAT & 33.82 & 68.01 & 67.85 \\
Meta-Baseline & 34.71 & 69.12 & 68.46 \\
\vicod{} & \textbf{50.00} & \textbf{72.50} & \textbf{72.52} \\
\bottomrule
\end{tabular}
\caption{Patient-level long-tailed diagnosis with access to the same
external memory. All values are percentages.}
\label{tab:appendix_same_memory}
\end{table}

\subsection{Cross-Modality Evaluation on OCTDL}
To examine transfer beyond FFA, we additionally evaluate \vicod{} and FEAT
on the public OCTDL dataset in an FFA-to-OCT setting.
As shown in Table~\ref{tab:appendix_octdl}, \vicod{} outperforms FEAT on
all four reported metrics, providing preliminary evidence of
cross-modality transfer.

\begin{table}[H]
\centering
\footnotesize
\setlength{\tabcolsep}{3pt}
\begin{tabular}{@{}lrrrr@{}}
\toprule
& \multicolumn{2}{c}{Image-level} & \multicolumn{2}{c}{Patient-level} \\
\cmidrule(lr){2-3}\cmidrule(l){4-5}
Method & Acc. & F1 & Acc. & F1 \\
\midrule
FEAT & 78.36 & 76.10 & 80.33 & 79.89 \\
\vicod{} & \textbf{80.54} & \textbf{79.39} & \textbf{84.87} & \textbf{86.21} \\
\bottomrule
\end{tabular}
\caption{Cross-modality evaluation on OCTDL (FFA to OCT).
All values are percentages.}
\label{tab:appendix_octdl}
\end{table}

\subsection{Robustness to Reduced Image Contrast}
We further examine the sensitivity of \vicod{} to reduced image contrast
by decreasing the contrast of query images by 30\%.
As shown in Table~\ref{tab:appendix_contrast}, patient-level Macro-F1
decreases by 1.81 percentage points. Aggregating multiple frames at the
patient level may help mitigate the influence of individual degraded
images.

\begin{table}[H]
\centering
\footnotesize
\begin{tabular}{@{}lr@{}}
\toprule
Query condition & Patient Macro-F1 \\
\midrule
Original & \textbf{85.73} \\
Contrast reduced by 30\% & 83.92 \\
\bottomrule
\end{tabular}
\caption{Sensitivity to reduced query-image contrast.
All values are percentages.}
\label{tab:appendix_contrast}
\end{table}

\subsection{Feature Aggregation}
We compare mean pooling of the final-layer patch tokens with the use of
the CLS token as the image representation. Mean pooling is motivated
by the masked-image-modeling pretraining of VisionFM and the need to
retain information from spatially distributed FFA lesions.
Table~\ref{tab:appendix_pooling} shows that mean pooling improves
patient-level Macro-F1 by 4.54 percentage points over the CLS token.

\begin{table}[H]
\centering
\footnotesize
\begin{tabular}{@{}lr@{}}
\toprule
Feature aggregation & Patient Macro-F1 \\
\midrule
CLS token & 81.19 \\
Patch-token mean pooling & \textbf{85.73} \\
\bottomrule
\end{tabular}
\caption{Comparison of visual feature aggregation strategies.
All values are percentages.}
\label{tab:appendix_pooling}
\end{table}

\section{Limitations}
\label{sec:appendix_limitations}

Our experiments demonstrate the potential of \vicod{} for adaptive
ophthalmic diagnosis. However, two limitations remain. First, further
evaluation on more diverse datasets is needed to assess its
generalizability across clinical settings. Second, as with other
data-driven diagnostic approaches, its performance may be affected by
the quality and availability of labeled clinical data.

\section{Data Availability}
\label{sec:appendix_data_availability}

Public release of the in-house dataset is planned subject to ethics
committee approval for public data sharing.

\FloatBarrier

\end{document}